\documentclass[lettersize,journal]{IEEEtran}

\usepackage{cite}
\usepackage{amsmath,amssymb,amsfonts}
\usepackage{algorithm}
\usepackage{algpseudocode}
\usepackage{graphicx}
\usepackage{etoolbox}
\usepackage{textcomp}
\usepackage{subcaption}
\usepackage{booktabs}
\usepackage{xcolor}
\usepackage{multirow}

\usepackage{cuted}
\usepackage{capt-of}

\usepackage[hidelinks]{hyperref}
\def\@IEEEpubidpullup{12\baselineskip}
\def\BibTeX{{\rm B\kern-.05em{\sc i\kern-.025em b}
\kern-.08em\TeX}}

\begin{document}

\IEEEoverridecommandlockouts

\IEEEpubid{%
\raisebox{-22pt}[0pt][0pt]{%
\begin{minipage}{\textwidth}
\centering\scriptsize
\copyright~2026 IEEE. Personal use of this material is
permitted. Permission from IEEE must be obtained for all
other uses, in any current or future media, including
reprinting/republishing this material for advertising or
promotional purposes, creating new collective works, for
resale or redistribution to servers or lists, or reuse of
any copyrighted component of this work in other works.
Author-accepted manuscript. IEEE Transactions on
Sustainable Computing, 2026.
DOI: \href{https://doi.org/10.1109/TSUSC.2026.3767491}
{10.1109/TSUSC.2026.3767491}.
\end{minipage}%
}%
}

\title{uFedProto: Unsupervised Prototype Based Federated Learning for Non‑IID  Load Forecasting}
\author{Yohannis~Kifle~Telila,
        Dumindu~Tissera,
        and~Katarina~Grolinger%
\thanks{Yohannis Kifle Telila, Dumindu Tissera, and Katarina Grolinger are with the Department of Electrical and Computer Engineering, Western University, London, ON, Canada.}
}
\markboth{Author-Accepted Manuscript ---
IEEE Transactions on Sustainable Computing, 2026}
{Telila \MakeLowercase{\textit{et al.}}: uFedProto}

\maketitle

\begin{abstract}
Accurate energy load forecasting is essential for the reliable and cost-effective operation of modern power systems. The increasing availability of energy consumption data from distributed sources, such as smart meters and IoT devices, offers new opportunities to improve forecasting accuracy. However, aggregating these sensitive data for centralized model training raises privacy concerns. Federated learning (FL) addresses this challenge by enabling privacy-preserving model training across distributed clients without sharing raw data. Nevertheless, heterogeneity in client data distributions often leads to slow convergence and degraded generalization. Recent federated prototype learning methods have demonstrated strong predictive performance and improved communication efficiency under Non-Independent and Identically Distributed (non-IID) environments by exchanging class level prototypes rather than full model updates. However, these approaches are designed for classification tasks and rely on discrete class labels, which prevents their application to federated energy load forecasting, a regression problem with continuous outputs. This paper proposes uFedProto, a federated supervised energy load forecasting approach
with unsupervised prototype learning under non-IID data distributions. uFedProto learns global prototypes without forecasting targets and aligns local representations with shared global prototypes through a contrastive regularization loss, enabling representation alignment for regression tasks. Extensive experiments on three real world energy datasets show that uFedProto consistently outperforms state-of-the-art FL methods across multiple backbone architectures, remains effective under model heterogeneity, and reduces communication overhead. Through reduced communication overhead and support for heterogeneous devices, uFedProto enables scalable and sustainable FL deployment across diverse edge environments.
\end{abstract}


\IEEEpeerreviewmaketitle

\section{Introduction}
As global energy consumption continues to grow, the importance of accurate energy load forecasting becomes increasingly critical. Even a 1\% increase in forecasting error can lead to approximately USD 10 million in additional annual operating costs due to inefficient scheduling and reserve allocation \cite{singh2019hybrid}. Moreover, Xcel Energy reported savings of \$2.5 million after reducing its forecasting error from 15.7\% to 12.2\% \cite{notton2018forecasting}. These economic and operational benefits motivate continued research into improved energy forecasting methods.

The increasing availability of energy data from smart meters, sensors, and IoT devices presents an opportunity to improve the accuracy of energy load forecasting. Modern energy monitoring systems rely on these distributed sensing infrastructures for accurate grid monitoring, demand response, and operational decision making. However, these data are often distributed across multiple devices and locations, which makes training traditional centralized Machine Learning (ML) models challenging, as they typically require all data to be aggregated and transferred to a central server for processing and training. Moreover, energy data are highly sensitive, as they can reveal detailed information about consumer behavior, raising privacy concerns \cite{vigurs2021customer}. 

Federated Learning (FL) offers a promising solution to these challenges by enabling multiple devices to collaboratively train a shared model in a decentralized manner without sharing raw data, thereby mitigating privacy concerns associated with data sharing \cite{Zhao-Joshua-FL25}. The most widely used algorithm in this setting is Federated Averaging (FedAvg), which combines local Stochastic Gradient Descent (SGD) on each client with a centralized server that performs model averaging \cite{Zhao-Joshua-FL25}. While it has shown success in certain applications, FedAvg introduces new challenges including slow and unstable convergence under Non-Independent and Identically Distributed (non-IID) data distribution and communication overhead \cite{zhang2025federated}. Practical FL based energy forecasting should consider not only forecasting accuracy, but also communication cost, device limitations, and deployment scalability. In smart grid environments, clients such as smart meters and IoT devices may have different memory, computational, and energy constraints. Supporting model heterogeneity is therefore important, as it allows resource constrained devices to participate with lightweight local models while still contributing useful knowledge to the global system.

Recent works on prototype learning in FL for classification tasks have shown superior predictive performance over existing FL methods in mitigating non-IID data challenges by exchanging class prototypes rather than full model updates \cite{tan2022fedproto, mu2023fedproc, tran2024fedntproto}. These approaches have also been shown to enhance communication efficiency and support training across heterogeneous client models \cite{tan2022fedproto, mu2023fedproc}. During training, clients compute local class prototypes, defined as the mean embeddings of samples belonging to each class in their local datasets, and share these embedding with the server, which then aggregates the received local prototypes to form global class prototypes. These global prototypes are then shared back to clients and used to guide local training through prototype alignment objectives.

In federated energy load forecasting, client data are often strongly non-IID due to differences in consumption behavior, building characteristics, and local conditions. Given the presence of shared high-level consumption patterns across clients, aligning latent representations through a shared global prototype across clients may improve generalization under such data heterogeneity. However, existing FL prototype based approaches are inherently classification based, as they rely on discrete class labels to define  prototypes and alignment objectives. This reliance prevents their use for federated energy load forecasting, a regression task where targets are continuous. Nevertheless, there remains lack of studies aimed at developing prototype learning approaches for federated energy load forecasting.

This paper proposes uFedProto, a federated energy load forecasting approach with unsupervised prototype learning tailored for energy forecasting under non-IID data distributions. Unlike existing prototype learning methods for classification, which rely on prototypes defined by class labels, uFedProto learns representative prototypes without requiring class labels, making it suitable for regression tasks. Moreover, uFedProto reduces communication overhead compared to conventional federated learning approaches by exchanging only prototypes instead of full model parameters or gradients.
The key contributions of this paper are as
follows:
\begin{enumerate} 
    \item Design of uFedProto, a federated energy load forecasting approach with
unsupervised prototype learning to address data heterogeneity across non-IID clients. By aligning client local representations through shared global prototypes, uFedProto mitigates data distribution shifts across non-IID clients. This design supports heterogeneous client models and architectures, making it suitable for practical industrial deployments while reducing communication overhead. 
    
    \item Formulation of prototype contrastive alignment mechanism that enables prototype learning for federated energy load forecasting without relying on discrete class labels.
    \item Comprehensive evaluation on real-world energy consumption datasets, demonstrating the effectiveness of uFedProto in improving federated energy load forecasting accuracy under non-IID data distributions, while remaining robust to model heterogeneity and reducing communication costs.
\end{enumerate}
The remainder of the paper is organized as follows: Section \ref{sec:rel_works} presents the related work, Section \ref{sec:uFedProto} details the proposed uFedProto, Section \ref{sec:eval} describes evaluation, and Section \ref{sec:result} presents results and analysis. Finally, Section \ref{sec:discussion} presents discussion and Section \ref{sec:conclusion} concludes the paper.

\section{Related Works}\label{sec:rel_works}
In recent years, Deep Learning (DL) approaches have gained popularity in energy load forecasting due to their ability to capture complex nonlinear patterns \cite{l2022transformer, danish2025kolmogorov}. While feed-forward and convolutional neural networks (CNNs) have been applied \cite{arif2020electricity}, they lack explicit mechanisms for modeling temporal dependencies. Recurrent models, particularly Long Short-Term Memory (LSTM) networks, address this limitation by capturing both short- and long-term temporal dynamics \cite{fekri2021deep}, with hybrid CNN–LSTM architectures further improving performance \cite{zhang2023novel}. These architectures can selectively retain relevant information over time, improving forecasting performance. More recently, Temporal Convolutional Networks (TCNs) and Transformer models have demonstrated strong performance in load forecasting by effectively modeling long-range dependencies, often outperforming Recurrent Neural Networks (RNN) based approaches in both household and city scale settings \cite{ danish2024leveraging, gu2025toward}.



Although these studies demonstrate strong load forecasting accuracy, most approaches remain centralized. With the increasing volume and geographic distribution of energy data from smart meters, sensors, and IoT devices, these centralized solutions require transferring large volumes of data to central servers, raising concerns about privacy, scalability, and communication overhead \cite{wang2024multiserver, Zhao-Joshua-FL25}. This highlights the need for decentralized and privacy-preserving forecasting approaches.

FL enables collaborative model training across distributed clients without sharing raw data, mitigating privacy and scalability limitations of centralized learning \cite{Zhao-Joshua-FL25}. However, FL suffers from slow and unstable convergence under non-IID client data and high communication overhead due to frequent parameter exchanges \cite{zhang2025federated}. To mitigate data heterogeneity, Yang et al.~\cite{yang2024clustering} proposed clustered FL, which learns multiple global models for groups of clients with similar data distributions. Federated Batch Normalization (FedBN), introduced by Li et al.~\cite{li2021fedbn}, reduces feature distribution shift by keeping batch normalization statistics local to each client. In addition, regularization based methods such as FedProx~\cite{li2020federated} and SCAFFOLD~\cite{karimireddy2020scaffold} explicitly constrain client drift in parameter space, while MOON~\cite{li2021model} mitigates representation drift through contrastive regularization. Deep Federated Adaptation (DFA) \cite{shi2022deep} further addresses non-IID residential load forecasting by combining federated global training with a local model adaptation. In DFA, a global forecasting model is first learned collaboratively across households, and then fine tuned locally for each target household to better capture client specific consumption patterns. While effective, these approaches rely on parameter level aggregation and do not explore the potential benefits of representation level alignment across heterogeneous clients. Moreover, most of these methods results in high communication costs.

Model heterogeneity is another challenge in FL due to variations in client hardware and computational capabilities \cite{long2020federated}. Knowledge distillation-based FL enables training across heterogeneous models \cite{ li2019heterogenous}, but typically depends on shared public datasets and degrades under severe non-IID conditions. Other approaches, including Neural Architecture Search (NAS) based FL \cite{zhu2021federated, chaoyang2020fednas} and neuron-matching methods such as FedMA \cite{wang2020federated}, primarily address architectural differences while overlooking data heterogeneity and communication efficiency. Communication reduction strategies based on client selection \cite{wen2023survey, du2022bandwidth} further reduce participation but risk excluding informative clients and still require full model transmission. Overall, existing methods inadequately address data heterogeneity, model heterogeneity, and communication efficiency in a unified manner. 

Recent work on prototype learning in FL for classification tasks has demonstrated promising results in addressing data heterogeneity, model heterogeneity, and communication efficiency \cite{tan2022fedproto, tran2024fedntproto, mu2023fedproc}. These approaches rely on class level prototypes, defined as representative feature vectors typically computed as the mean embedding of samples within a class. Tan et al. \cite{tan2022fedproto} proposed Federated Prototype Learning (FedProto), which exchanges these prototypes instead of model gradients to improve FL performance under non-IID data distribution. The authors further demonstrated the potential of FedProto as a communication-efficient and robust approach for handling model heterogeneity in FL. Mu et al. \cite{mu2023fedproc} proposed FedProc, which utilizes contrastive regularization loss to align client local embedding with global prototypes. More recently, Tran et al. \cite{tran2024fedntproto} proposed FedNTProto, a prototype-based FL method specifically designed to handle both data and model heterogeneity. Prototype learning in FL is inherently communication-efficient compared to sharing full model update parameters \cite{tan2022fedproto, tran2024fedntproto} as it share only a small set of low-dimensional class-level prototypes rather than high-dimensional model updates.  

Although prototype-based FL approaches have demonstrated strong performance in mitigating non-IID data distributions and reducing communication overhead in classification tasks, their reliance on discrete class labels prevents their application to regression problems with continuous outputs. This limitation reveals a key research gap in extending prototype learning to federated regression settings, particularly for energy forecasting. To address this gap, we propose Unsupervised Federated Prototype Learning (uFedProto) for load forecasting, which learns global prototypes without discrete class labels and uses them to align local client representations.


\section{uFedProto}\label{sec:uFedProto}
This section introduces uFedProto, which combines supervised energy load
forecasting with unsupervised prototype learning for energy load forecasting under non-IID data distributions. 
In uFedProto, a set of global prototypes is initialized and maintained by the  server and shared across all participating clients. Each client uses a local encoder to project its energy load data into a latent embedding space. During local training, a contrastive regularization loss is employed to pull these local embeddings closer to the most relevant global prototype and push them away from less relevant ones. This encourages alignment between local and global representations, promoting consistency and improving generalization across heterogeneous clients. 

\subsection{Optimization Objective}\label{subsection:optimization-objective}

The objective of uFedProto is to solve a joint optimization problem across a distributed set of clients. Unlike classification-based prototype learning methods, where discrete class labels are used to define
class specific prototypes, uFedProto operates in a continuous regression
setting where such class assignments are unavailable. Instead, each client
constructs local prototypes from the latent representations learned by its
encoder, which are subsequently aggregated to form global prototypes that
characterize shared patterns in the latent representation space across
clients. The global prototypes, formed by aggregating the local client prototypes, provide shared reference points in the latent space, allowing each client to align its local embeddings with common representation patterns while minimizing its local forecasting loss. At communication round $t$, the current global prototype matrix $\mathbf{P}^{(g,t)}$ is fixed while the client model parameters are optimized as:

\begin{equation}\label{global_objective}
\min_{\{\boldsymbol{\omega}_i,\boldsymbol{\nu}_i\}_{i=1}^{N_c}}
\sum_{i=1}^{N_c}
\left[
\mathcal{L}_S(D_i)
+
\lambda
\mathcal{L}_C(D_i;\mathbf{P}^{(g,t)})
\right].
\end{equation}

\noindent where $\boldsymbol{\omega}_i$ and $\boldsymbol{\nu}_i$ denote the encoder and prediction network parameters of client $i$, respectively,
and $\mathbf{P}^{(g,t)}$ denotes the fixed global prototype matrix at
communication round $t$. The term $\mathcal{L}_S$ is the supervised forecasting loss, while $\mathcal{L}_C$ is the contrastive regularization loss that aligns each latent embedding with its closest global prototype over local client dataset $D_i$. The hyperparameter $\lambda$ controls the contribution of the prototype based regularization term. Thus, uFedProto alternates between client-side model optimization and server-side prototype updates using the
resulting client representations.

\begin{figure*}[t]
    \centering
    \includegraphics[width=0.6\textwidth, height=0.27\textheight]{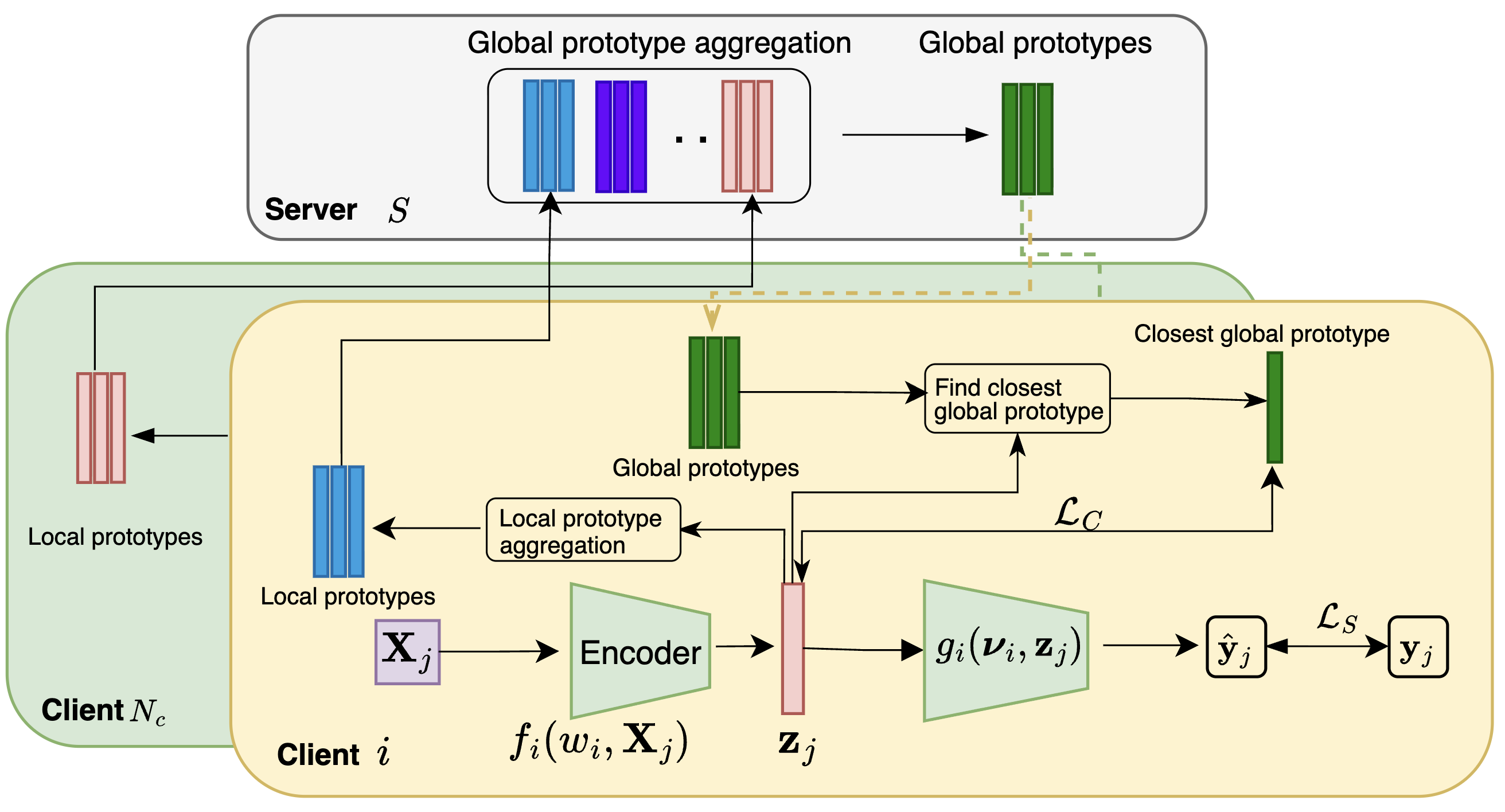}
    \caption{Overview of the proposed uFedProto approach.}
    \label{fig:fed-proto-framework}
\end{figure*}

Fig.~\ref{fig:fed-proto-framework} depicts the overall uFedProto architecture, while Algorithm~\ref{alg:uFedProto} and the following subsections provide details.

\subsection{Server-side Global Prototype Initialization}\label{subsection:proto-initialization}
The uFedProto begins with the server initializing global prototypes $\mathbf{P}^{(g)} \in \mathbb{R}^{d \times K}$, as outlined in Algorithm~\ref{alg:uFedProto}, Line~\ref{lst:line:serv_init}, where $d$ denotes the dimension of the latent embedding space
and $K$ denotes the number of global prototypes. The global prototypes are initialized randomly within the $d$-dimensional latent space and normalized to unit length. Random initialization is used as the server has no prior knowledge of the distributed latent structure before the first communication round. The initialized prototypes provide initial reference points for client-side representation learning and are subsequently updated using local prototypes computed from client representations, allowing them to progressively adapt to the shared latent structure across clients.  \ 
A global prototype is represented as a vector $\mathbf{p}_k^{(g)} \in \mathbb{R}^{d}$ for $k = 1, \dots, K$, and the collection of all prototypes forms the global prototype matrix $\mathbf{P}^{(g)}$. Each global prototype $\mathbf{p}_k^{(g)}$ is sampled independently from a uniform distribution over the $d$-dimensional space and then normalized to unit length:
\begin{equation}
\mathbf{p}_k^{(g)} \leftarrow
\frac{\mathbf{p}_k^{(g)}}{\lVert \mathbf{p}_k^{(g)} \rVert_2 + \epsilon} .
\end{equation}
\noindent where $\epsilon$ is a small constant added for numerical stability to avoid division by zero.



In the first global training round, the initialized global prototypes are passed to the clients (Algorithm~\ref{alg:uFedProto}, Line~\ref{lst:line:local_update}), where they serve as global references that guide and regularize local client training.  In subsequent rounds, the global prototypes are updated by aggregating the local prototypes returned from the clients (Algorithm~\ref{alg:uFedProto}, Line~\ref{lst:line:global_prototype_update}), and are passed to clients for the next global round of local training.

\subsection{Client-side Operations} 


Each client $i$ holds a local multivariate time series data represented as $\mathbf{X^i} \in \mathbb{R}^{m_i \times n \times f }$, where $m_i$ is the number of data samples at client $i$, $n$ is the number of time steps within each sample, and $f$ is the number of features. Each data sample $\mathbf{X_j}  \in \mathbb{R}^{n \times f}$ is generated using a sliding window approach \cite{l2022transformer}, which segments the continuous time series data into overlapping sequences by sliding a window of $n$ readings across the sequence. The model then uses each sample $\mathbf{X_j} \in \mathbb{R}^{n \times f}$ to predict the energy usage for the subsequent $h$ hours, denoted as $y_j \in \mathbb{R}^{h}$. Thus, the local dataset for client $i$ is $D_i = \{(\mathbf{X}_j, \mathbf{y}_j)\}_{j=1}^{m_i}$.



Client-side training begins with each client $i$ receiving the global
prototype $\mathbf{P}^{(g)}$ from the server
(Algorithm~\ref{alg:uFedProto}, Line~\ref{localupdate}). Each client then
optimizes its local model parameters on the local dataset $D_i$ for $E$ epochs.
As shown in Fig.~\ref{fig:fed-proto-framework} and
Algorithm~\ref{alg:uFedProto}, Line~\ref{lst:line:comp_latent}, client
$i$ processes each input sample $\mathbf{X}_j \in D_i$ through an encoder
network $f_i(\boldsymbol{\omega}_i, \mathbf{X}_j)$, parameterized by
$\boldsymbol{\omega}_i$, which maps $\mathbf{X}_j$ to a latent embedding
$\mathbf{z}_j \in \mathbb{R}^{d}$, where $d$ is the dimension of the
latent embedding space. The latent representation $\mathbf{z}_j$ is then
passed to a prediction network $g_i(\boldsymbol{\nu}_i, \mathbf{z}_j)$,
parameterized by $\boldsymbol{\nu}_i$, which generates an $h$ step ahead
prediction $\hat{\mathbf{y}}_j$
(Algorithm~\ref{alg:uFedProto}, Line~\ref{lst:line:obtainprediction}).
This prediction is used to compute the supervised loss $\mathcal{L}_s$
(Algorithm~\ref{alg:uFedProto}, Line~\ref{lst:line:supervised_loss}), defined as the Mean Absolute Error (MAE):
\begin{equation}\label{ls_supervised_loss}
\mathcal{L}_S(\mathbf{X}_j, \mathbf{y}_j)
=
\left\lVert
\hat{\mathbf{y}}_j - \mathbf{y}_j
\right\rVert_1 .
\end{equation}


Additionally, a contrastive regularization loss $\mathcal{L}_C$ is proposed to align each latent embedding with its closest global prototype. First, we identify the closest global prototype to each latent embedding $\mathbf{z}_j$ (Algorithm~\ref{alg:uFedProto}, Line~\ref{lst:line:ass_latent}). To determine the closest global prototypes, both the latent embedding $\mathbf{z}_j$ and all global prototypes $\mathbf{P}^{(g)}$ are first projected onto the unit sphere to ensure that cosine similarity can be used for comparison. Specifically, the latent embedding is normalized as:
\begin{equation}
    \mathbf{z}_j \leftarrow \frac{\mathbf{z}_j}{\|\mathbf{z}_j\|_2}.
\end{equation}
where $\mathbf{z}_j$ is the latent embedding corresponding to sample $\mathbf{X}_j$. The index of the nearest global prototype for the latent embedding $\mathbf{z}_j$ is then determined by selecting the prototype that minimizes cosine similarity with $\mathbf{z}_j$:
\begin{equation} \label{assign_proto}
    k_j^* = \arg\max_{k \in \{1, \dots, K\}} \; \mathbf{z}_j^\top \mathbf{p}_k^{(g)}.
\end{equation}
where $\mathbf{p}_k^{(g)}$ denotes the $k$-th global prototype in $\mathbf{P}^{(g)}$ and  $k_j^*$ denotes the index of the closest prototype for sample $\mathbf{X}_j$. The corresponding matched global prototype is represented as $\mathbf{p}_{k_j^*}^{(g)} \in \mathbb{R}^{d}$.

\begin{algorithm}[t]
\small
\caption{uFedProto}
\textbf{Input:} Number of clients $N_c$, datasets $\{D_i\}_{i=1}^{N_c}$, 
number of prototypes $K$, latent dimension $d$, 
local model parameters $\{\boldsymbol{\omega}_i, \boldsymbol{\nu}_i\}_{i=1}^{N_c}$
\begin{algorithmic}[1]

\Statex \hspace{-0.5 cm} \textbf{Server executes:}
\State Initialize global prototype matrix $\mathbf{P}^{(g)} \in \mathbb{R}^{d \times K}$.
\label{lst:line:serv_init}

\For{each global round $t = 1,2,\dots$}
    \label{lst:line:com_round}
    \For{each client $i \in \{1,\dots,N_c\}$ \textbf{in parallel}}
        \State $(\mathbf{P}_i^{(l)}, \{|D_{i,k}|\}_{k=1}^{K}) 
        \gets$ \Call{LocalUpdate}{$\mathbf{P}^{(g)}$}
        \label{lst:line:local_update}
    \EndFor
    \State Update global prototypes using (\ref{glob_aggregate}).
    \label{lst:line:global_prototype_update}
\EndFor

\Statex \hspace{-0.5 cm} \textbf{Client update:}

\Procedure{LocalUpdate}{$\mathbf{P}^{(g)}$}
\label{localupdate}

    \For{each epoch $e = 1,\dots,E$}
        \For{each $(\mathbf{X}_j, \mathbf{y}_j) \in D_i$}

            \State $\mathbf{z}_j \gets f_i(\boldsymbol{\omega}_i, \mathbf{X}_j)$
            \label{lst:line:comp_latent}

            \State $\hat{\mathbf{y}}_j \gets g_i(\boldsymbol{\nu}_i, \mathbf{z}_j)$
            \label{lst:line:obtainprediction}

            \State Compute supervised loss 
            $\mathcal{L}_S(\mathbf{X}_j, \mathbf{y}_j)$ 
            using (\ref{ls_supervised_loss})
            \label{lst:line:supervised_loss}

            \State Assign $\mathbf{z}_j$ to closest global prototype using (\ref{assign_proto}) 
            \label{lst:line:ass_latent}

            \State Compute contrastive loss 
            $\mathcal{L}_C(\mathbf{X}_j)$ 
            using (\ref{cl_cont_loss})
            \label{cont_reg_loss_compute}

            \State $\mathcal{L}(\mathbf{X}_j, \mathbf{y}_j)
            \gets
            \mathcal{L}_S(\mathbf{X}_j, \mathbf{y}_j)
            + \lambda \mathcal{L}_C(\mathbf{X}_j)$
            \label{lst:line:compute_loss}

            \State Update $\{\boldsymbol{\omega}_i, \boldsymbol{\nu}_i\}
            \leftarrow
            \{\boldsymbol{\omega}_i, \boldsymbol{\nu}_i\}
            - \eta \nabla \mathcal{L}(\mathbf{X}_j, \mathbf{y}_j)$
            \label{lst:line:update_model_parameter}

        \EndFor
    \EndFor

    \Statex \hspace{-0.5 cm} \textbf{// Additional forward pass for prototype allocation}

    \For{each $(\mathbf{X}_j, \mathbf{y}_j) \in D_i$} \label{forward_pass_alg}
        \State $\mathbf{z}_j \gets f_i(\boldsymbol{\omega}_i, \mathbf{X}_j)$ \label{forward_compute_zj}
        \State $k_j^* \gets \arg\max_{k} \mathbf{z}_j^\top \mathbf{p}_k^{(g)}$ \label{forward_compute_kstar}
        \State Add $\mathbf{z}_j$ to set $D_{i,k_j^*}$ \label{forward_collect_zj}
        \label{lst:line:proto_accumulate}
    \EndFor

    \For{each $k = 1,\dots,K$}
        \State $\mathbf{p}_{i,k}^{(l)} 
        \gets 
        \frac{1}{|D_{i,k}|}
        \sum_{\mathbf{z}_j \in D_{i,k}} \mathbf{z}_j$ \label{forward_compute_localprototype}
    \EndFor

    \State \Return 
    $\mathbf{P}_i^{(l)} =
    \{\mathbf{p}_{i,k}^{(l)}\}_{k=1}^{K}$,
    $\{|D_{i,k}|\}_{k=1}^{K}$
    \label{lst:line:send_local_proto}

\EndProcedure

\end{algorithmic}
\label{alg:uFedProto}
\end{algorithm}

A contrastive regularization loss $\mathcal{L}_C$ is then introduced to
encourage the local embedding to align closely with its nearest global
prototype (Algorithm~\ref{alg:uFedProto},
Line~\ref{cont_reg_loss_compute}). This loss leverages the contrastive
principle of pulling similar instances closer together in the latent
space while pushing dissimilar instances apart \cite{chen2020simple}.
Formally, the $\mathcal{L}_C$ loss for a sample
$\mathbf{X}_j$ is defined as: 
\begin{equation}\label{cl_cont_loss}
\mathcal{L}_C(\mathbf{X}_j)
=
-
\log
\frac{
\exp\left(
\mathbf{z}_j^\top
\mathbf{p}_{k_j^*}^{(g)} / \tau
\right)
}{
\sum_{k=1}^{K}
\exp\left(
\mathbf{z}_j^\top
\mathbf{p}_k^{(g)} / \tau
\right)
}.
\end{equation}
where,  $\mathbf{p}_{k_j^*}^{(g)} \in \mathbb{R}^{d}$ is
the assigned closest prototype to $\mathbf{z}_j$, and
$\mathbf{p}_k^{(g)}$ denotes the $k$-th global prototype. The temperature
parameter $\tau$ scales the similarities. This loss maximizes the
similarity between $\mathbf{z}_j$ and its assigned prototype while
minimizing its similarity to all other global prototypes, promoting separation among prototype associated regions and helping
mitigate prototype collapse.

The total loss is formulated as
(Algorithm~\ref{alg:uFedProto},
Line~\ref{lst:line:compute_loss})
\begin{equation}\label{loss_eq}
\mathcal{L}(\mathbf{X}_j, \mathbf{y}_j)
=
\mathcal{L}_S(\mathbf{X}_j, \mathbf{y}_j)
+
\lambda \mathcal{L}_C(\mathbf{X}_j).
\end{equation}
where $\mathcal{L}_S(\mathbf{X}_j, \mathbf{y}_j)$ is the supervised
regression loss and $\lambda$ regulates the contribution of
$\mathcal{L}_C$. The client updates its model parameters
$\{\boldsymbol{\omega}_i, \boldsymbol{\nu}_i\}$ using gradient descent
on the total loss (Algorithm~\ref{alg:uFedProto},
Line~\ref{lst:line:update_model_parameter}).



After the final local training epoch in each training round, an additional forward pass is performed over the local dataset $D_i$ to compute the local
prototypes (Algorithm~\ref{alg:uFedProto},
Line~\ref{forward_pass_alg}). Each client $i$ computes a
set of $K$ local prototypes,
$\mathbf{P}_i^{(l)} =
\{\mathbf{p}_{i,1}^{(l)}, \dots,
\mathbf{p}_{i,K}^{(l)}\}$,
where $\mathbf{p}_{i,k}^{(l)} \in \mathbb{R}^{d}$.
These prototypes serve as cluster centroids that summarize
the structure of the client’s latent embedding space. During this
pass, the encoder generates the latent embedding $\mathbf{z}_j$ using
the final encoder parameters
(Algorithm~\ref{alg:uFedProto}, Line~\ref{forward_compute_zj}). Each
embedding $\mathbf{z}_j$ is assigned to its nearest global prototype index by
$k_j^*$ (Algorithm~\ref{alg:uFedProto}, Line~\ref{forward_compute_kstar}) and grouped into the corresponding set $D_{i,k} = \{\mathbf{z}_j \mid k_j^* = k\},$ (Algorithm~\ref{alg:uFedProto}, Line~\ref{forward_collect_zj}). 

The $k$-th local prototype of client $i$, denoted as
$\mathbf{p}_{i,k}^{(l)}$, is computed as the mean of all latent embeddings assigned to prototype index $k$:

 \begin{equation}\label{local_proto}
\mathbf{p}_{i,k}^{(l)}
=
\frac{1}{|D_{i,k}|}
\sum_{\mathbf{z}_j \in D_{i,k}}
\mathbf{z}_j,
\qquad |D_{i,k}|>0.
\end{equation}

where $|D_{i,k}|$ denotes the number of latent embeddings assigned to
prototype index $k$
(Algorithm~\ref{alg:uFedProto}, Line~\ref{forward_compute_localprototype}).
These local prototypes are then transmitted to the server,
along with the number of latent embeddings
associated with each prototype, for weighted aggregation
(Algorithm~\ref{alg:uFedProto},
Line~\ref{lst:line:send_local_proto}).

\subsection{Server-side Aggregation}
The server-side aggregation stage enables uFedProto to maintain a representative set of global prototype patterns,guiding clients toward learning shared prototype representations across clients. The aggregation is performed using weighted averaging of local prototypes. The $k$-th global prototype $\mathbf{p}_k^{(g)}$ is computed as:

\begin{equation}\label{glob_aggregate}
\mathbf{p}_k^{(g,t+1)}
=
\frac{
\sum_{i=1}^{N_c}
|D_{i,k}|
\mathbf{p}_{i,k}^{(l)}
}{
\sum_{i=1}^{N_c}
|D_{i,k}|
},
\qquad
\sum_{i=1}^{N_c}|D_{i,k}|>0.
\end{equation}

where $N_c$ denotes the total number of clients, $K$ is the number of
global prototypes, and $|D_{i,k}|$ represents the number of local
embeddings assigned to prototype index $k$ at client $i$. Since each local prototype is computed as the mean of its assigned latent representations,
substituting ~\eqref{local_proto} into~\eqref{glob_aggregate} gives
\begin{equation}
\mathbf{p}_k^{(g)}
=
\frac{
\sum_{i=1}^{N_c}
\sum_{\mathbf{z}_j \in D_{i,k}}
\mathbf{z}_j
}{
\sum_{i=1}^{N_c}
|D_{i,k}|
}.
\label{eq:global_centroid}
\end{equation}
Thus, the weighted aggregation is equivalent to computing the mean of all
latent representations assigned to prototype $k$ across participating
clients. This update
step is outlined in Algorithm~\ref{alg:uFedProto},
Line~\ref{lst:line:global_prototype_update}. The resulting global
prototypes capture shared latent representation patterns across clients.

After the aggregation step (Algorithm~\ref{alg:uFedProto}, Line ~\ref{lst:line:global_prototype_update}), the updated global prototypes are broadcast to all participating clients for the next global training round, where they guide local representation learning and prototype refinement. The process is repeated until convergence. Through iterative prototype exchanging, clients align their local embeddings with the shared global prototypes.

\subsection{Theoretical Analysis }
We provide a theoretical analysis of uFedProto from two perspectives. First, we establish a prototype-based  forecasting bound to examine the relationship between prototype guided representation alignment and the corresponding forecast outputs. Second, we analyze the convergence behavior of uFedProto by deriving an upper bound on the local objective after 
one communication round and establish a sufficient condition for convergence.

{\setlength{\parindent}{0pt}
\subsubsection{{\textbf{Prototype-Based Forecasting Bound}}}
\mbox{}\\
\noindent\textbf{Assumption 1. (Lipschitz Continuity).}
}
The forecasting network $g_i$ of client $i$ is
$L_{g_i}$-Lipschitz continuous over the latent representation space, i.e.,
\begin{equation}
\left\|
g_i(\boldsymbol{\nu}_i,\mathbf{z}_a)
-
g_i(\boldsymbol{\nu}_i,\mathbf{z}_b)
\right\|_2
\le
L_{g_i}
\left\|
\mathbf{z}_a-\mathbf{z}_b
\right\|_2,
\label{eq:lipschitz_forecast}
\end{equation}
for any two latent representations $\mathbf{z}_a$ and $\mathbf{z}_b$.
This assumption ensures that nearby latent representations cannot produce
arbitrarily different forecasts.

\noindent\textbf{Theorem 1. (Prototype-Based Forecasting Bound).}
Let Assumption~1 hold. Consider two latent representations
$\mathbf{z}_a$ and $\mathbf{z}_b$ assigned to the same global prototype
$\mathbf{p}_k^{(g)}$. Introducing the shared prototype
$\mathbf{p}_k^{(g)}$ as an intermediate point, their difference can be
written as
\begin{equation}
\mathbf{z}_a-\mathbf{z}_b
=
\left(\mathbf{z}_a-\mathbf{p}_k^{(g)}\right)
+
\left(\mathbf{p}_k^{(g)}-\mathbf{z}_b\right).
\end{equation}

\noindent Taking the $\ell_2$-norm on both sides and applying the triangle inequality,
$\|\mathbf{a}+\mathbf{b}\|_2
\le
\|\mathbf{a}\|_2+\|\mathbf{b}\|_2$, gives
\begin{align}
\left\|
\mathbf{z}_a-\mathbf{z}_b
\right\|_2
&=
\left\|
\left(\mathbf{z}_a-\mathbf{p}_k^{(g)}\right)
+
\left(\mathbf{p}_k^{(g)}-\mathbf{z}_b\right)
\right\|_2
\nonumber\\
&\le
\left\|
\mathbf{z}_a-\mathbf{p}_k^{(g)}
\right\|_2
+
\left\|
\mathbf{z}_b-\mathbf{p}_k^{(g)}
\right\|_2.
\label{eq:proto_triangle}
\end{align}

\noindent From Assumption~1,
\begin{equation}
\left\|
g_i(\boldsymbol{\nu}_i,\mathbf{z}_a)
-
g_i(\boldsymbol{\nu}_i,\mathbf{z}_b)
\right\|_2
\le
L_{g_i}
\left\|
\mathbf{z}_a-\mathbf{z}_b
\right\|_2.
\label{eq:proto_assumption}
\end{equation}

\noindent Substituting the bound in~\eqref{eq:proto_triangle} into the inequality~\eqref{eq:proto_assumption} yields
\begin{equation}
\begin{aligned}
&\left\|
g_i(\boldsymbol{\nu}_i,\mathbf{z}_a)
-
g_i(\boldsymbol{\nu}_i,\mathbf{z}_b)
\right\|_2 \\
&\quad \leq L_{g_i}
\left(
\left\|\mathbf{z}_a-\mathbf{p}_k^{(g)}\right\|_2
+
\left\|\mathbf{z}_b-\mathbf{p}_k^{(g)}\right\|_2
\right).
\end{aligned}
\label{eq:proto_forecast_bound}
\end{equation}

\noindent Suppose both representations satisfy
\begin{equation}
\left\|
\mathbf{z}_a-\mathbf{p}_k^{(g)}
\right\|_2
\le \epsilon
\qquad \text{and} \qquad
\left\|
\mathbf{z}_b-\mathbf{p}_k^{(g)}
\right\|_2
\le \epsilon.
\end{equation}
where $\epsilon > 0$ is a constant representing an upper bound on the representation to prototype distance. Then,
\begin{equation}
\left\|
g_i(\boldsymbol{\nu}_i,\mathbf{z}_a)
-
g_i(\boldsymbol{\nu}_i,\mathbf{z}_b)
\right\|_2
\le
2L_{g_i}\epsilon.
\label{eq:proto_forecast_corollary}
\end{equation}

\noindent This result shows that tighter alignment of latent representations around a
shared global prototype yields a tighter upper bound on the discrepancy
between their corresponding forecast outputs. 

Recall that both latent representations and global
prototypes are normalized by its own norm (Equation (4)) before cosine similarity computation. Therefore,
\begin{equation}
\|\mathbf{z}_j\|_2
=
\|\mathbf{p}_k^{(g)}\|_2
=
1.
\end{equation}
For unit normalized vectors,
\begin{align}
\left\|
\mathbf{z}_j-\mathbf{p}_k^{(g)}
\right\|_2^2
&=
\|\mathbf{z}_j\|_2^2
+
\|\mathbf{p}_k^{(g)}\|_2^2
-
2\mathbf{z}_j^\top\mathbf{p}_k^{(g)}
\nonumber\\
&=
2-2\mathbf{z}_j^\top\mathbf{p}_k^{(g)}.
\label{eq:cosine_euclidean_relation}
\end{align}

\noindent Thus, the inner product
$\mathbf{z}_j^\top\mathbf{p}_k^{(g)}$ is equal to their cosine similarity $cos(\mathbf{z}_j,\mathbf{p}_k^{(g)})$.
Hence, Eq.~\eqref{eq:cosine_euclidean_relation} shows that cosine
similarity and squared Euclidean distance are inversely related. As
$\mathbf{z}_j^\top\mathbf{p}_k^{(g)}$ increases, the distance $\|\mathbf{z}_j-\mathbf{p}_k^{(g)}\|_2$ decreases.  Since minimizing
$\mathcal{L}_C$ in Eq. (6) encourages greater similarity with the assigned prototype relative to the remaining prototypes, it promotes smaller distance terms in (15). Thus, the
contrastive regularization loss provides a direct mechanism for tightening
the prototype based forecasting bound, while $\mathcal{L}_S$ directly
optimizes the forecasting target.

\subsubsection{{\textbf{Convergence Analysis}}}
\mbox{}\\
{
We analyze the convergence of uFedProto by examining how the 
local objective changes from one communication round to the next. Each communication round consists of local model training followed  by global prototype aggregation. Thus, changes in the local objective depend on the changes introduced by both local model optimization and global prototype aggregation.

Let $\boldsymbol{\theta}_i =(\boldsymbol{\omega}_i,\boldsymbol{\nu}_i)$ denote the local model parameters of client $i$, where $\boldsymbol{\omega}_i$ and $\boldsymbol{\nu}_i$ are the encoder and prediction network parameters, respectively. Based on the optimization objective in~\eqref{global_objective} and the total loss in~\eqref{loss_eq}, the local objective over the local dataset $D_i$ can be expressed as

\begin{equation}
\begin{aligned}
F_i(\boldsymbol{\theta}_i,\mathbf{P}^{(g)})
=
\frac{1}{m_i}\sum_{j=1}^{m_i}
\Big[&\mathcal{L}_S(\mathbf{X}_j,\mathbf{y}_j)+\lambda\mathcal{L}_C(\mathbf{X}_j)\Big],
\end{aligned}
\label{eq:local_objective}
\end{equation}

\noindent where $m_i$ denotes the number of samples at client $i$. During communication round $t$, the local model parameters are updated from $\boldsymbol{\theta}_i^{(t)}$ to
$\boldsymbol{\theta}_i^{(t+1)}$, while the global prototypes $\mathbf{P}^{(g,t)}$ remain fixed. Accordingly, the change in the local objective during local model optimization can be defined as 

\begin{equation}
\begin{aligned}
\Delta_i^{(t)}
={}&F_i(\boldsymbol{\theta}_i^{(t)},\mathbf{P}^{(g,t)})
-F_i(\boldsymbol{\theta}_i^{(t+1)},\mathbf{P}^{(g,t)}).
\end{aligned}
\label{eq:local_objective_reduction}
\end{equation}
\noindent A positive value of $\Delta_i^{(t)}$ indicates a reduction in the local objective.
Subsequently, the server updates the global prototypes from $\mathbf{P}^{(g,t)}$ to $\mathbf{P}^{(g,t+1)}$
using~\eqref{glob_aggregate}, while the local model parameters remain unchanged. To quantify this update, we define the maximum
change in the normalized global prototypes over one
communication round as

\begin{equation}
\delta_t =
\max_{1\leq k\leq K}
\left\|
\mathbf{p}_k^{(g,t+1)}
-
\mathbf{p}_k^{(g,t)}
\right\|_2,
\label{eq:global_prototype_variation}
\end{equation}

\noindent where $\mathbf{p}_k^{(g,t)}$ and
$\mathbf{p}_k^{(g,t+1)}$ denote the unit normalized
$k$-th global prototypes before and after global
prototype aggregation, respectively.

\noindent\textbf{Theorem 2. (One Round Objective Deviation).}
For an arbitrary client $i$, the
local objective after one communication round satisfies

\begin{equation}
F_i^{(t+1)}
\leq
F_i^{(t)}
-
\Delta_i^{(t)}
+
\frac{2\lambda}{\tau}\delta_t,
\label{eq:one_round_deviation}
\end{equation}

\noindent where $F_i^{(t)}$, defined as
$F_i^{(t)}=F_i(\boldsymbol{\theta}_i^{(t)},\mathbf{P}^{(g,t)})$,
denotes the local objective value of client $i$ at the
beginning of communication round $t$, $\Delta_i^{(t)}$
quantifies the change in the local objective during
local training, and $2\lambda\delta_t/\tau$ bounds
the potential increase in the local objective introduced
by global prototype aggregation.

We now derive a sufficient condition for convergence of 
the local objective values in uFedProto by ensuring that 
the local objective does not increase from one communication 
round to the next, i.e., $F_i^{(t+1)}-F_i^{(t)}\leq0$. Rearranging the one round objective deviation bound
in~\eqref{eq:one_round_deviation} gives

\begin{equation}
F_i^{(t+1)}-F_i^{(t)}
\leq
-\Delta_i^{(t)}+\frac{2\lambda}{\tau}\delta_t.
\end{equation}

\noindent To ensure that the local objective does not
increase after one communication round, it is sufficient
to impose

\begin{equation}
-\Delta_i^{(t)}+\frac{2\lambda}{\tau}\delta_t
\leq0.
\end{equation}

\noindent Rearranging this inequality yields

\begin{equation}
\Delta_i^{(t)}
\geq
\frac{2\lambda}{\tau}\delta_t.
\label{eq:convergence_condition}
\end{equation}

\noindent This condition requires that the objective
reduction achieved during local model optimization is
at least as large as the upper bound on the potential
objective increase introduced by global prototype
aggregation. If the condition
in~\eqref{eq:convergence_condition} holds for every
communication round, the sequence of local objective
values is monotonically nonincreasing. Furthermore,
since both the supervised forecasting loss and the
contrastive regularization loss are nonnegative and
$\lambda\geq0$, the local objective is bounded below
by zero. Therefore, by the monotone convergence
theorem, the sequence of local objective values
converges to a finite limit. Thus,
\eqref{eq:convergence_condition} establishes a
sufficient condition for convergence of the local
objective values in uFedProto.

The detailed proof of Theorem~2 is provided in Section~I  of the supplementary material.

}

\section{Evaluation Methodology}\label{sec:eval}
This section describes the dataset and evaluation metrics used in assessing the proposed uFedProto approach, followed by non-IID data heterogeneity analysis and a detailed description of the experimental setup.

\subsection{Dataset, preprocessing and evaluation metrics}
The evaluation of uFedProto is performed using three real world energy consumption datasets. Dataset~1 and Dataset~2 are residential energy consumption datasets provided by a local electricity distribution company in London, Ontario, Canada. Dataset~3 is obtained from the Building Data Genome Project 2 (BDG2) \cite{Miller2020-yc}, which contains hourly energy measurements from non-residential buildings across multiple sites. Dataset~1 consists of 48 months of hourly energy consumption data from 19 households, while Dataset~2 contains 7 months of hourly energy consumption data from 100 households. For Dataset~3, we randomly selected 100 buildings across multiple sites, each with at least 99\% observation coverage over a 24 month period. These datasets provide distinct real-world non-IID client data distributions arising naturally from differences in consumption patterns and household and building characteristics. The residential datasets undergo the utility's standard Validation, Editing, and Estimation (VEE) process, through which missing or invalid readings are corrected before the data are made available for analysis. As a result, the data used in our experiments does not contain substantial residual gaps or irregular sampling.

In the FL setup, each household in Dataset~1 and Dataset~2 and each building
in Dataset~3 is treated as an independent client. For each time step, five features are constructed, including historical consumption, hour of day, day of week, day of month, and month of year. For each client, the time series is first divided chronologically into 70\% training data and 30\% test data to preserve temporal order. Min--Max normalization parameters are estimated using only the training portion and are then applied to both the training and test data. The normalized data are subsequently transformed into input--output samples using a sliding window with an input length of $n=168$ hours (seven days), a forecasting horizon of $h=24$ hours, and a stride of 1. Consequently, each input sample is represented as $\mathbf{X}_j \in \mathbb{R}^{168 \times 5}$ and is used to predict the subsequent 24 hours of energy consumption. The prediction performance is evaluated using three commonly employed regression metrics in consumer energy forecasting, Root Mean Squared Error (RMSE), Mean Absolute Error (MAE), and Symmetric Mean Absolute Percentage Error (SMAPE) \cite{danish2025kolmogorov}.

All experiments are implemented in Python using the PyTorch deep learning framework and executed on a machine equipped with an NVIDIA RTX 6000 Ada Generation GPU.

\subsection{Non-IID data analysis}
In FL, non-IID data refers to differences in local data distributions across clients, often caused by variations in user behavior, environment, or device characteristics. In energy forecasting, non-IID data may arise from diverse household consumption patterns influenced by factors such as family size, appliance use, occupancy, and seasonal behaviors. The following analysis is
conducted using Dataset~1.
 
\begin{figure*}[t]
    \centering
\includegraphics[width=0.85\textwidth]{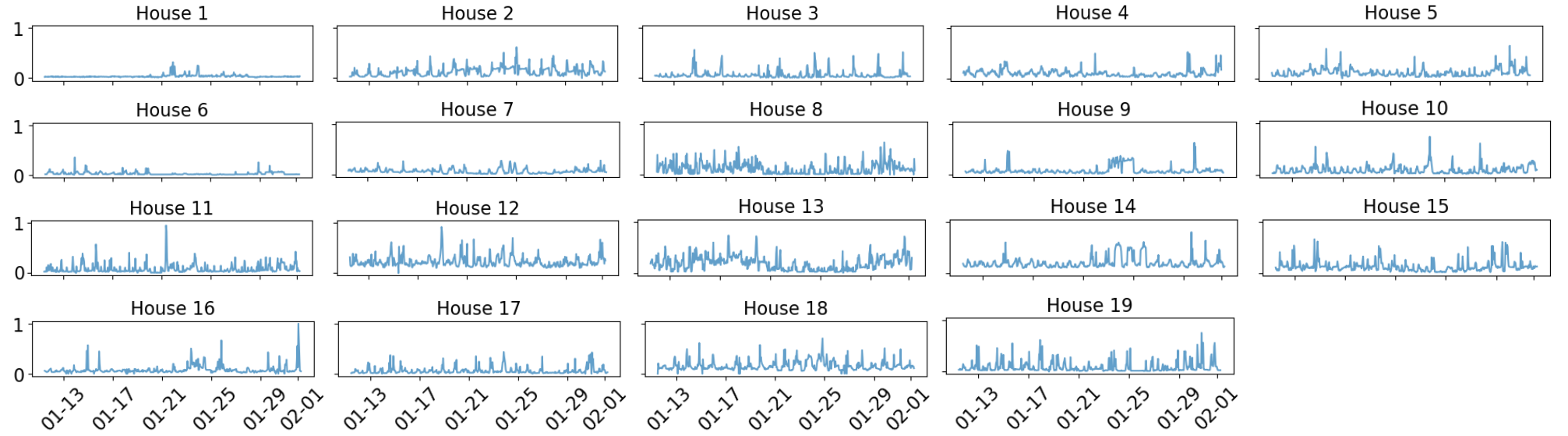}
    \caption{Sample energy consumption data from each of the houses}
    \label{fig:sample-data-plot}
\end{figure*}

Fig. \ref{fig:sample-data-plot} shows a sample segment of the household energy consumption from Dataset~1. Some houses exhibit relatively stable and low energy usage (e.g., Houses 1, 4, and 7), while others display frequent peaks and irregular fluctuations (e.g., Houses 2, 12, and 15). This noticeable variation reflects differences in household behavior and consumption habits, indicating the non-IID nature of the dataset.

\begin{figure}[t]
    \centering
    \includegraphics[width=0.85\linewidth]{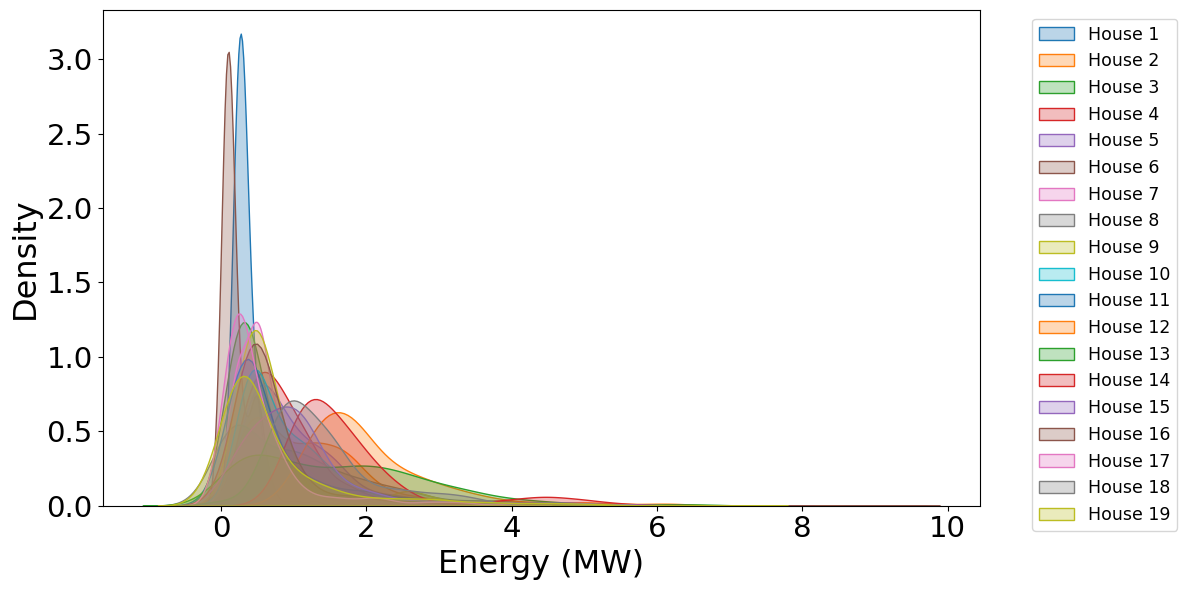}
    \caption{Density Plots of Energy Consumption by House}
    \label{fig:density-plot}
\end{figure}

Furthermore, Fig. \ref{fig:density-plot} shows the probability density distribution of energy consumption for each of the 19 households in Dataset~1. It can be observed that houses have different shapes of the distributions which suggests that the consumption data distributions among houses are different.

\begin{figure}[t]
    \centering
    \includegraphics[width=0.6\linewidth]{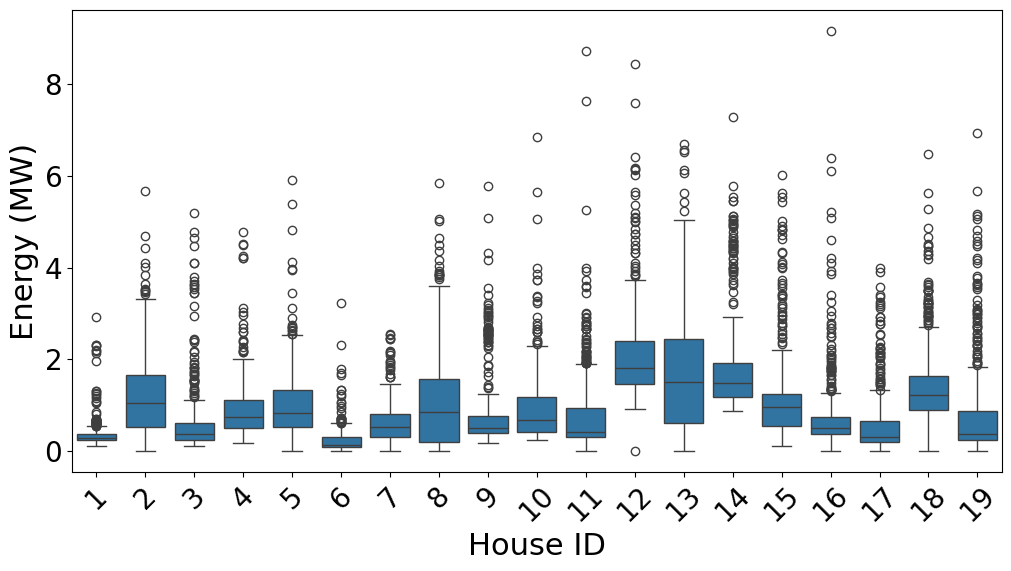}
    \caption{Boxplots of Energy Consumption by House}
    \label{fig:placeholder2}
\end{figure}

The non-IID nature of the dataset is further confirmed by the box plots in Fig. \ref{fig:placeholder2}, which visualize the energy consumption distribution for each household. 
The plot reveals heterogeneity across clients, with clear variations in median consumption, data spread (interquartile range), and the frequency of outliers. Similar patterns were observed on the Dataset~2 and Dataset~3.





\subsection{Experimental setup}
This section presents the benchmark methods considered for comparison, describes the backbone models and local representations, and outlines the hyperparameter optimization. To ensure equivalent training conditions,
all federated learning methods were trained for a maximum of 200 global
communication rounds with three local training epochs per round.


\subsubsection{Benchmark methods}
To evaluate uFedProto, we compare it against representative federated learning algorithms designed to address non-IID data heterogeneity. FedAvg \cite{Zhao-Joshua-FL25} is used as the standard parameter averaging baseline. FedProx \cite{li2020federated} introduces a proximal regularization term to stabilize local updates under heterogeneous data distributions. FedBN \cite{li2021fedbn} mitigates feature distribution shift by maintaining client-specific batch normalization parameters. MOON \cite{li2021model} employs contrastive regularization to reduce client drift at the representation level. SCAFFOLD \cite{karimireddy2020scaffold} utilizes control variates to correct update bias and improve convergence in non-IID settings. DFA \cite{shi2022deep} combines FL with local model adaptation, where a global model is first learned through FedAvg and then adapted to each target household to improve personalization under non-IID load distributions.

Together, these methods provide a comprehensive benchmark for evaluating uFedProto under non-IID data settings.
\subsubsection{Backbone Models and Local Representation}
To evaluate the robustness of uFedProto across diverse temporal modeling strategies commonly used in energy load forecasting, three backbone architectures, namely LSTM, TCN, and Transformer are considered. These models represent recurrent, convolutional, and attention-based approaches to capturing temporal dependencies, enabling a comprehensive assessment of uFedProto under different sequence modeling mechanisms. 

In uFedProto, each client employs a local encoder that maps multivariate time-series inputs into a fixed-dimensional latent representation used for both forecasting and prototype contrastive alignment. For the LSTM backbone, the hidden representation is obtained from the hidden state of the final LSTM layer, which encodes the aggregated temporal information of the input sequence. In the TCN model, the input is processed by stacked dilated causal convolutional layers with residual connections, and the representation is extracted from the final temporal position of the last convolutional feature map. For the Transformer model, an encoder-only architecture is used, and the representation is obtained from the final encoder output.

\subsubsection{Hyperparameter Optimization}
To ensure a fair comparison, Bayesian optimization~\cite{snoek2012practical} was employed for automated hyperparameter tuning of uFedProto and all FL techniques considered for comparison, with each algorithm optimized independently within its respective search space. Each method was tuned independently using the same Bayesian optimization
budget of 150 trials for each dataset and backbone architecture. All methods
used the same data splits and evaluation criterion during hyperparameter
selection. The complete hyperparameter search space is summarized in Table~\ref{table:hyperparameter-search-space}. Several hyperparameters are algorithm or model specific. In particular, the temperature parameter ($\tau$), number of prototypes ($K$), and regularization coefficient ($\lambda$) are unique to uFedProto, the proximal term is specific to FedProx, and the number of attention heads applies only to transformer models. All remaining hyperparameters are shared across models to ensure a fair evaluation. Furthermore, the learning rate was optimized using the ReduceLROnPlateau \cite{danish2025kolmogorov} schedule for all techniques including uFedProto, which automatically reduces the learning rate if there is no performance improvement.
\begin{table}[t]
\caption{Hyperparameter search space used for tuning uFedProto and baseline federated learning methods}
\centering
\setlength{\tabcolsep}{1.5pt}
\renewcommand{\arraystretch}{1.05}
\begin{tabular}{llll}
\toprule
\textbf{Hyperparameter} & \textbf{Algorithm} & \textbf{Model} & \textbf{Search range} \\
\midrule
Temperature ($\tau$)                 & uFedProto & All         & [0.01, 0.2] \\
Number of prototypes ($K$)           & uFedProto & All         & [6, 48] \\
Regularization coefficient ($\lambda$) & uFedProto & All         & [0.1, 0.95] \\
Proximal term                        & FedProx   & All         & [0.01, 0.1] \\
Prototype initialization             & uFedProto & All         & \{random, orthogonal\} \\
Learning rate                        & All       & All         & [1e\textsuperscript{-1}, 1e\textsuperscript{-5}] \\
Number of layers                     & All       & All         & \{1, 2, 3, 4\} \\
Number of heads                      & All       & Transformer & \{2, 4, 6, 8\} \\
Hidden layer dimension               & All       & All         & \{64, 128, 256\} \\
Optimizer                            & All       & All         & \{AdamW, SGD, Adam\} \\
Dropout                              & All       & All         & [0.1, 0.5] \\
Kernel size                          & All       & TCN         & \{3, 5, 7\} \\
\bottomrule
\end{tabular}
\label{table:hyperparameter-search-space}
\end{table}

In our implementation of uFedProto, the backbone architectures were selected based on hyperparameter optimization. For the LSTM model, a single LSTM layer with a hidden dimension of 256 achieved optimal performance across both datasets. The TCN model with 4 temporal layers, a hidden dimension of 128 and a kernel size of 5 was found to be most effective for both datasets. For Transformer models, 2 encoder layers with 4 attention heads were optimal for Dataset 1, while four layers with eight attention heads were selected for Dataset 2.

The temperature parameter $\tau$ varied across model and dataset: for LSTM models the optimal value was 0.1, TCN models converge between 0.07–0.1, and Transformer models converge with 0.05. Similarly, the regularization coefficient ($\lambda$) was selected from the range 0.1–0.3 for LSTM and TCN models, whereas values between 0.2–0.4 were selected for Transformer models across both datasets. The optimal number of prototypes was $K=12$ for Dataset~1 and Dataset~3,
and $K=36$ for Dataset~2, reflecting higher data heterogeneity.  All benchmark models were trained using the MAE loss function. This experimental setup ensures fair comparison. 
\section{Results and Analysis}\label{sec:result}
This section compares uFedProto with state-of-the-art FL approaches, evaluates its performance under model heterogeneity, and presents ablation studies and sensitivity analyses.
\subsection{uFedProto comparison with state-of-the-art}
Tables~\ref{tab:combined_dataset_results} and~\ref{tab:dataset3_results}
present the forecasting performance of uFedProto across the three datasets. The optimal number of global prototypes is set to $K=12$ for Dataset~1 and Dataset~3, and $K=36$ for Dataset~2, as obtained from hyperparameter tuning.  We include centralized learning for comparison with the FL settings, where all client datasets are combined to train a single central model. 

On Dataset~1, across all backbone models and evaluation metrics, uFedProto consistently outperforms the baseline approaches. The centralized model generally outperformed FedAvg across the three backbone architectures. However, uFedProto and the other FL baselines achieved lower forecasting errors overall. Under the LSTM backbone, uFedProto achieves the lowest error across all metrics, surpassing MOON, FedProx, FedBN, SCAFFOLD and DFA. Similarly,  for the TCN backbone, uFedProto again achieves the best overall performance among all FL approaches, with a more pronounced performance gap relative to FedProx and FedBN. For the Transformer backbone, uFedProto again demonstrates superior performance across all metrics, confirming its robustness across diverse model architectures.

Overall, these results indicate that uFedProto generalizes well across different backbone models, consistently delivering performance improvements on Dataset~1. In contrast, state-of-the-art baselines such as MOON and SCAFFOLD exhibit competitive performance for specific backbone architectures but fail to maintain comparable consistency across all models.

Table~\ref{tab:combined_dataset_results} also includes results for Dataset~2 which includes a larger number of clients. In this setting, again across all backbone architectures and evaluation metrics, uFedProto again consistently achieves the lowest forecasting errors. Similar to Dataset~1, the centralized model generally outperforms FedAvg across the three backbone architectures, while uFedProto and the other FL baselines achieve lower forecasting errors overall. With the LSTM backbone, uFedProto attains an MAE of 0.11, an RMSE of 0.13, and a SMAPE of 13.39\%, outperforming all baseline methods. Similar performance gains are observed for the TCN backbone, where uFedProto achieves the lowest MAE (0.09), RMSE (0.12), and SMAPE (12.65\%). For the Transformer backbone, uFedProto again delivers the best overall results across all metrics, indicating robust generalization under increased client diversity. 

\begin{table*}[t]
\caption{Forecasting performance comparison on Dataset~1 and Dataset~2}
\centering
\hspace*{-0.6cm}
\setlength{\tabcolsep}{2.8pt}{
\begin{tabular}{lccccccccc|ccccccccc}
\toprule
\multirow{3}{*}{\textbf{Approach}}
& \multicolumn{9}{c}{\textbf{Dataset~1}}
& \multicolumn{9}{c}{\textbf{Dataset~2}} \\
\cmidrule(lr){2-10} \cmidrule(lr){11-19}

& \multicolumn{3}{c}{\textbf{LSTM}}
& \multicolumn{3}{c}{\textbf{TCN}}
& \multicolumn{3}{c}{\textbf{Transformer}}
& \multicolumn{3}{c}{\textbf{LSTM}}
& \multicolumn{3}{c}{\textbf{TCN}}
& \multicolumn{3}{c}{\textbf{Transformer}} \\
\cmidrule(lr){2-4} \cmidrule(lr){5-7} \cmidrule(lr){8-10}
\cmidrule(lr){11-13} \cmidrule(lr){14-16} \cmidrule(lr){17-19}

& MAE & RMSE & SMAPE
& MAE & RMSE & SMAPE
& MAE & RMSE & SMAPE
& MAE & RMSE & SMAPE
& MAE & RMSE & SMAPE
& MAE & RMSE & SMAPE \\
\midrule
Central
& 0.18 & 0.23 & 23.10
& 0.23 & 0.24 & 22.60
& 0.20 & 0.24 & 21.80
& 0.16 & 0.21 & 19.90
& 0.15 & 0.18 & 18.10
& 0.18 & 0.21 & 22.40\\
\midrule

FedAvg
& 0.19 & 0.25 & 24.65
& 0.23 & 0.26 & 25.45
& 0.21 & 0.24 & 23.40
& 0.17 & 0.23 & 22.82
& 0.16 & 0.22 & 21.56
& 0.21 & 0.25 & 24.01 \\

FedProx
& 0.17 & 0.21 & 22.12
& 0.21 & 0.23 & 21.53
& 0.20 & 0.23 & 20.16
& 0.16 & 0.21 & 18.88
& 0.14 & 0.16 & 16.68
& 0.18 & 0.21 & 22.21 \\

FedBN
& 0.18 & 0.22 & 23.02
& 0.22 & 0.24 & 22.15
& 0.19 & 0.22 & 19.25
& 0.14 & 0.20 & 16.32
& 0.15 & 0.17 & 17.20
& 0.16 & 0.19 & 21.64 \\

MOON
& 0.15 & 0.19 & 19.11
& 0.19 & 0.20 & 18.32
& 0.20 & 0.21 & 18.35
& 0.13 & 0.17 & 15.29
& 0.12 & 0.14 & 14.65
& 0.14 & 0.16 & 18.26 \\

SCAFFOLD
& 0.16 & 0.22 & 22.35
& 0.15 & 0.19 & 18.16
& 0.19 & 0.23 & 20.75
& 0.15 & 0.20 & 17.65
& 0.13 & 0.15 & 15.45
& 0.15 & 0.17 & 20.18 \\

DFA
& 0.17 & 0.20  & 20.43
& 0.16 & 0.22 & 19.34
& 0.18 & 0.22 & 18.59
& 0.13 & 0.15 & 15.13
& 0.11 & 0.13 & 14.96
& 0.16 & 0.18 & 21.34 \\

\textbf{uFedProto}
& \textbf{0.13} & \textbf{0.17} & \textbf{18.61}
& \textbf{0.12} & \textbf{0.15} & \textbf{16.43}
& \textbf{0.16} & \textbf{0.19} & \textbf{17.61}
& \textbf{0.11} & \textbf{0.13} & \textbf{13.39}
& \textbf{0.09} & \textbf{0.12} & \textbf{12.65}
& \textbf{0.12} & \textbf{0.14} & \textbf{15.56} \\
\bottomrule
\end{tabular}
}
\label{tab:combined_dataset_results}
\end{table*}

Across both Dataset~1 and Dataset~2, the state-of-the-art baselines MOON and SCAFFOLD demonstrate competitive performance for certain backbone architectures. However, their improvements are not consistently observed across all models. In contrast, uFedProto maintains stable and superior performance across all backbone architectures on both datasets, highlighting uFedProto ability to generalize well across different backbone models and datasets.

\begin{table}[t]
\caption{Forecasting performance comparison on Dataset~3}
\centering
\hspace*{-0.6cm}
\footnotesize
\setlength{\tabcolsep}{1.4pt}
\renewcommand{\arraystretch}{1.1}
\begin{tabular}{lccccccccc}
\toprule
\multirow{2}{*}{\textbf{Approach}}
& \multicolumn{3}{c}{\textbf{LSTM}}
& \multicolumn{3}{c}{\textbf{TCN}}
& \multicolumn{3}{c}{\textbf{Transformer}} \\
\cmidrule(lr){2-4}
\cmidrule(lr){5-7}
\cmidrule(lr){8-10}

& MAE & RMSE & SMAPE
& MAE & RMSE & SMAPE
& MAE & RMSE & SMAPE \\
\midrule

Central
& 0.22 & 0.28 & 5.43
& 0.19 & 0.27 & 5.38
& 0.18 & 0.25 & 4.40 \\
\midrule

FedAvg
& 0.25 & 0.29 & 5.42
& 0.26 & 0.27 & 5.02
& 0.15 & 0.18 & 5.18 \\

FedProx
& 0.22 & 0.26 & 4.70
& 0.24 & 0.28 & 4.81
& 0.17 & 0.21 & 3.89 \\

FedBN
& 0.19 & 0.22 & 3.92
& 0.18 & 0.24 & 3.81
& 0.16 & 0.19 & 3.56 \\

MOON
& 0.23 & 0.28 & 4.94
& 0.22 & 0.28 & 5.23
& 0.19 & 0.22 & 4.15 \\

SCAFFOLD
& 0.18 & 0.21 & 3.81
& 0.16 & 0.22 & 3.67
& 0.14 & 0.16 & 2.91 \\

DFA
& 0.22 & 0.27 & 4.92
& 0.23 & 0.27 & 4.53
& 0.18 & 0.24 & 4.45 \\

\textbf{uFedProto}
& \textbf{0.15} & \textbf{0.18} & \textbf{3.21}
& \textbf{0.13} & \textbf{0.19} & \textbf{3.16}
& \textbf{0.11} & \textbf{0.13} & \textbf{2.79} \\

\bottomrule
\end{tabular}
\label{tab:dataset3_results}
\end{table}

Table~\ref{tab:dataset3_results} presents the evaluation of uFedProto on non-residential
building energy consumption. uFedProto achieves the lowest forecasting errors
among the federated learning methods across the LSTM, TCN, and Transformer
backbones. These results provide further evidence of the effectiveness of uFedProto across different energy consumption settings and model
architectures.

Table~\ref{tab:multiseed_results} reports the mean and standard deviation
over five random seed runs using the TCN backbone. Among the baselines, SCAFFOLD and DFA achieved competitive
performance in the main evaluation and were selected for the this
comparison. uFedProto consistently achieves lower mean forecasting errors than
SCAFFOLD and DFA across all three datasets and evaluation metrics. Moreover, the relatively small standard deviations further indicate stable performance across different random seeds.

\begin{table}[t]

\caption{Performance comparison over five random seeds using the TCN backbone}
\centering
\setlength{\tabcolsep}{5pt}
\renewcommand{\arraystretch}{1.05}

\begin{tabular}{lccc}
\toprule
\multirow{2}{*}{\textbf{Method}}
& \multicolumn{3}{c}{\textbf{TCN}} \\
\cmidrule(lr){2-4}

& MAE & RMSE & SMAPE \\
\midrule

\multicolumn{4}{l}{\textbf{Dataset 1}} \\

SCAFFOLD
& $0.153 \pm 0.004$
& $0.192 \pm 0.007$
& $18.300 \pm 0.208$ \\

DFA
& $0.159 \pm 0.005$
& $0.219 \pm 0.009$
& $19.196 \pm 0.408$ \\

\textbf{uFedProto}
& $\mathbf{0.124 \pm 0.008}$
& $\mathbf{0.150 \pm 0.006}$
& $\mathbf{16.358 \pm 0.319}$ \\

\midrule
\multicolumn{4}{l}{\textbf{Dataset 2}} \\

SCAFFOLD
& $0.126 \pm 0.011$
& $0.147 \pm 0.007$
& $15.166 \pm 0.670$ \\

DFA
& $0.112 \pm 0.005$
& $0.134 \pm 0.008$
& $15.078 \pm 0.420$ \\

\textbf{uFedProto}
& $\mathbf{0.090 \pm 0.003}$
& $\mathbf{0.118 \pm 0.006}$
& $\mathbf{12.538 \pm 0.341}$ \\

\midrule
\multicolumn{4}{l}{\textbf{Dataset 3}} \\

SCAFFOLD
& $0.164 \pm 0.010$
& $0.226 \pm 0.014$
& $3.700 \pm 0.199$ \\

DFA
& $0.241 \pm 0.011$
& $0.282 \pm 0.008$
& $4.630 \pm 0.213$ \\

\textbf{uFedProto}
& $\mathbf{0.127 \pm 0.006}$
& $\mathbf{0.187 \pm 0.007}$
& $\mathbf{3.084 \pm 0.138}$ \\

\bottomrule
\end{tabular}
\label{tab:multiseed_results}
\end{table}

To assess whether the observed performance differences among FL algorithms are statistically significant, we conducted non-parametric paired statistical tests using per-client MAE values obtained with the TCN model. Because the FL algorithms were compared on the same set of clients and no distributional assumptions were made, we first applied the Friedman test to evaluate global differences in performance across algorithms. For Dataset~1, the Friedman test revealed a statistically significant difference among algorithms ($\chi^2 = 59.87$, $p = 1.29 \times 10^{-11}$). Similarly, for Dataset~2, a highly significant effect was observed ($\chi^2 = 389.08$, $p = 6.69 \times 10^{-82}$), rejecting the null hypothesis that all algorithms perform equivalently.

Following this, pairwise post-hoc comparisons were performed between uFedProto and each baseline using the Wilcoxon signed-rank test with Holm’s correction. Across both datasets, uFedProto demonstrated statistically significant improvements over FedAvg, FedProx, FedBN, MOON, DFA, and SCAFFOLD. Holm-adjusted $p$-values ranged from $1.9 \times 10^{-5}$ to $5.3 \times 10^{-5}$ for Dataset~1 and from $1.9 \times 10^{-17}$ to $3.1 \times 10^{-17}$ for Dataset~2, confirming the robustness of uFedProto’s performance gains.

\begin{figure*}[t]
    \centering

    \begin{subfigure}{0.33\textwidth}
        \centering
        \includegraphics[width=\linewidth]{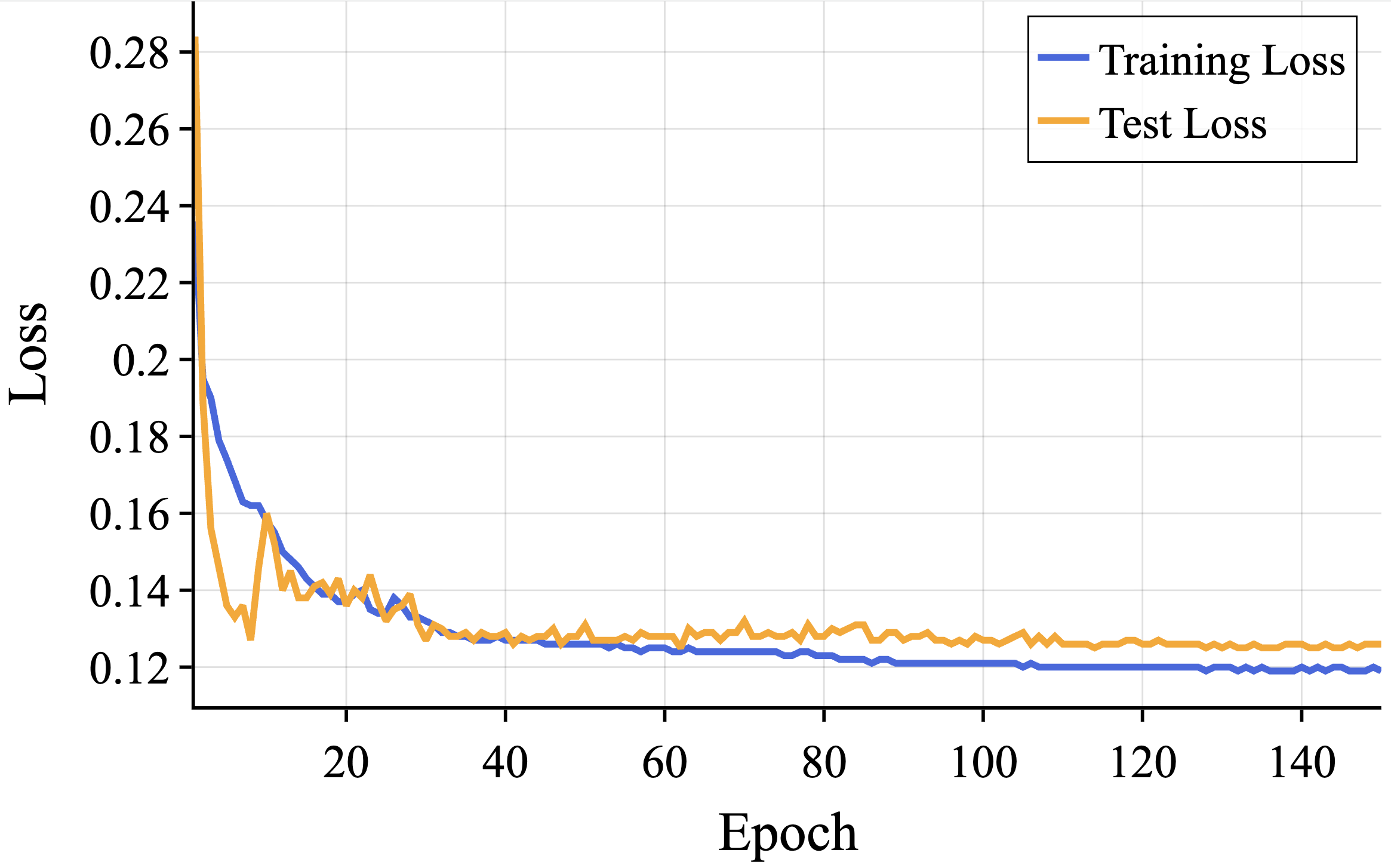}
        \caption{Dataset 1}
        \label{fig:conv_d1}
    \end{subfigure}
    \hfill
    \begin{subfigure}{0.33\textwidth}
        \centering
        \includegraphics[width=\linewidth]{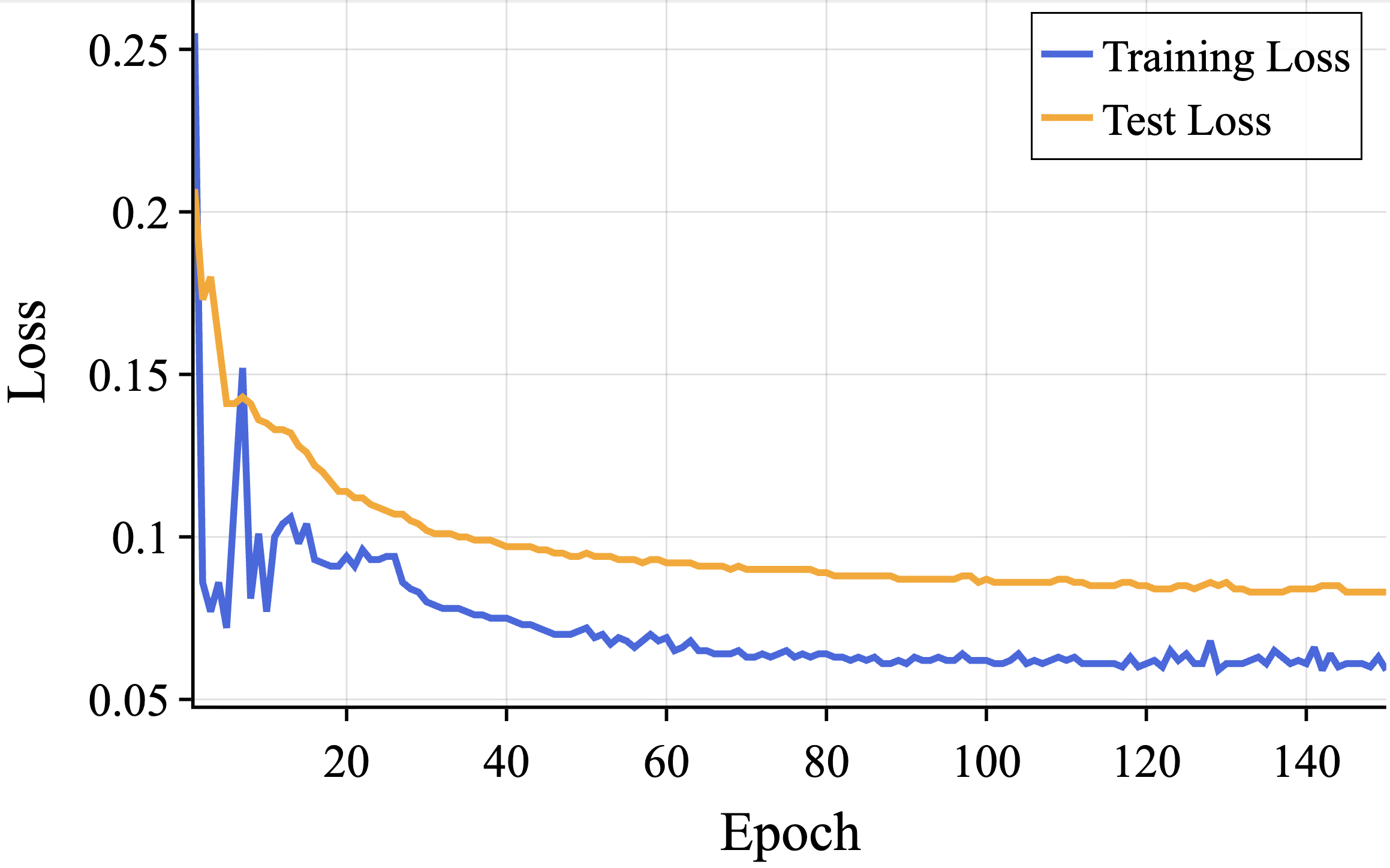}
        \caption{Dataset 2}
        \label{fig:conv_d2}
    \end{subfigure}
    \hfill
    \begin{subfigure}{0.32\textwidth}
        \centering
        \includegraphics[width=\linewidth]{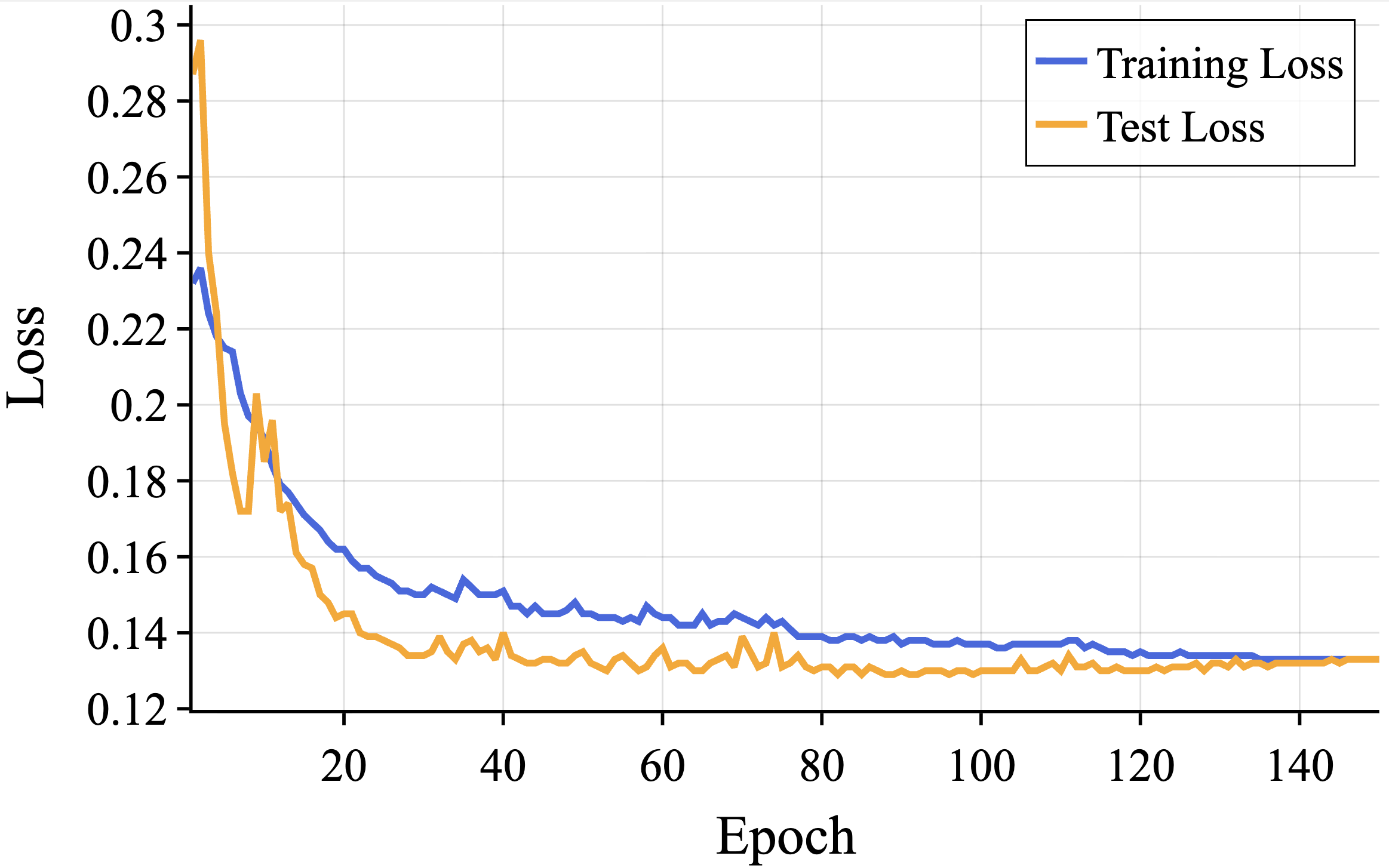}
        \caption{Dataset 3}
        \label{fig:conv_d3}
    \end{subfigure}

    \caption{Training and test loss convergence of uFedProto using the TCN backbone across the three datasets.}
    \label{fig:ufedproto_convergence}
\end{figure*}

\begin{figure}[t]
    \centering
    \hspace*{-0.4cm}
    \includegraphics[width=0.9\linewidth]{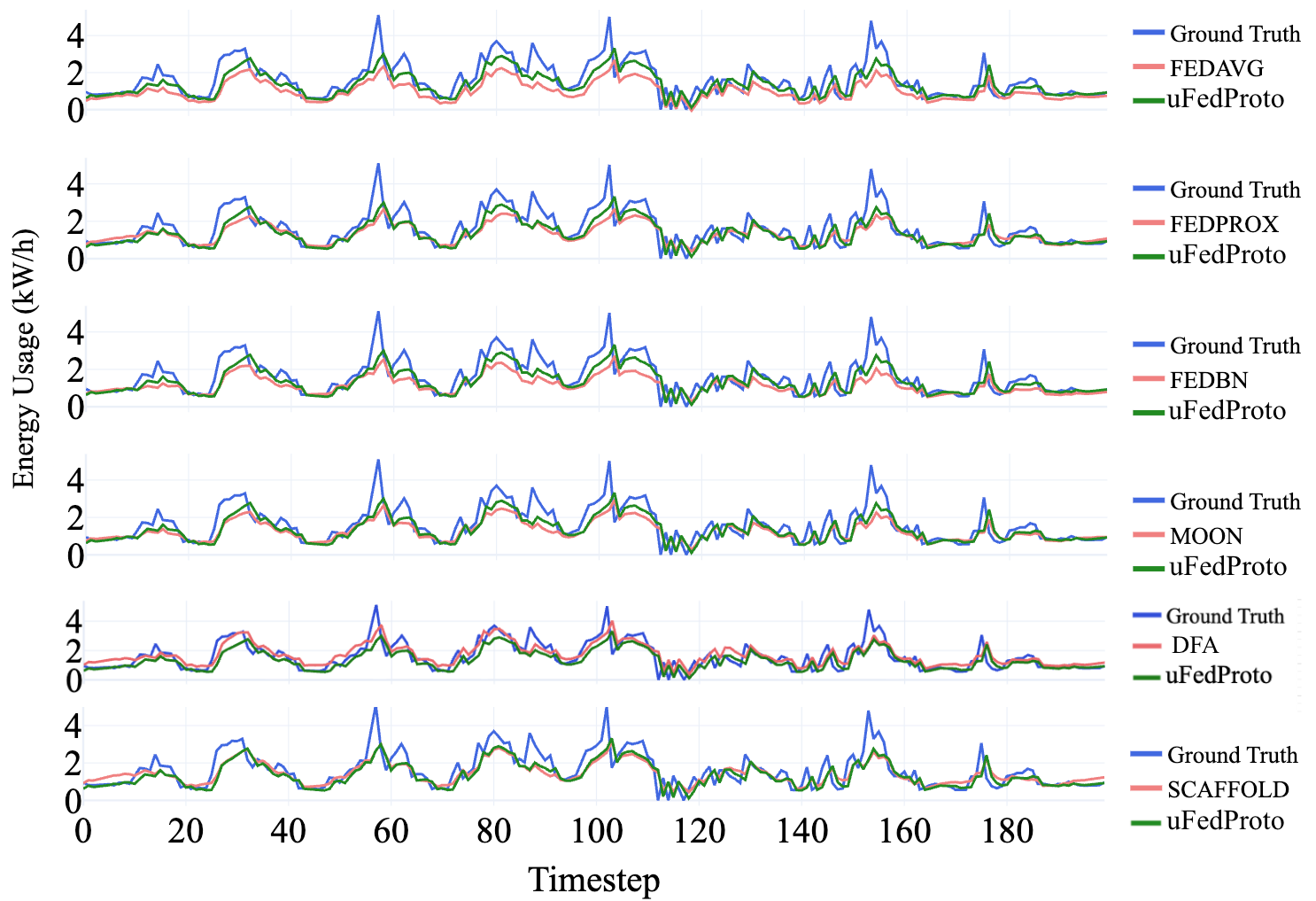}
    \caption{Energy forecasting comparison between baseline algorithms and uFedProto for Client~17.}
    \label{fig:forecasting_plots}
\end{figure}

Fig.~\ref{fig:forecasting_plots} visualizes the 24-hour ahead forecasting performance of the baseline FL algorithms and the proposed uFedProto for Client~17.
Across all comparisons, uFedProto follows the ground truth energy usage more closely than the baseline algorithms. In particular, uFedProto more accurately captures both the magnitude and timing of consumption peaks around timesteps 30, 60, and 150, while baseline methods especially MOON and FedBN tend to underpredict during high-demand intervals. Methods such as FedProx, MOON, DFA, and SCAFFOLD provide improved alignment but still exhibit deviations from the actual usage pattern.

\subsection{Convergence and prototype evolution analysis}

We further illustrate uFedProto's training behavior through convergence analysis and prototype evolution.

\begin{figure}[t]
    \centering  
\includegraphics[width=\columnwidth]{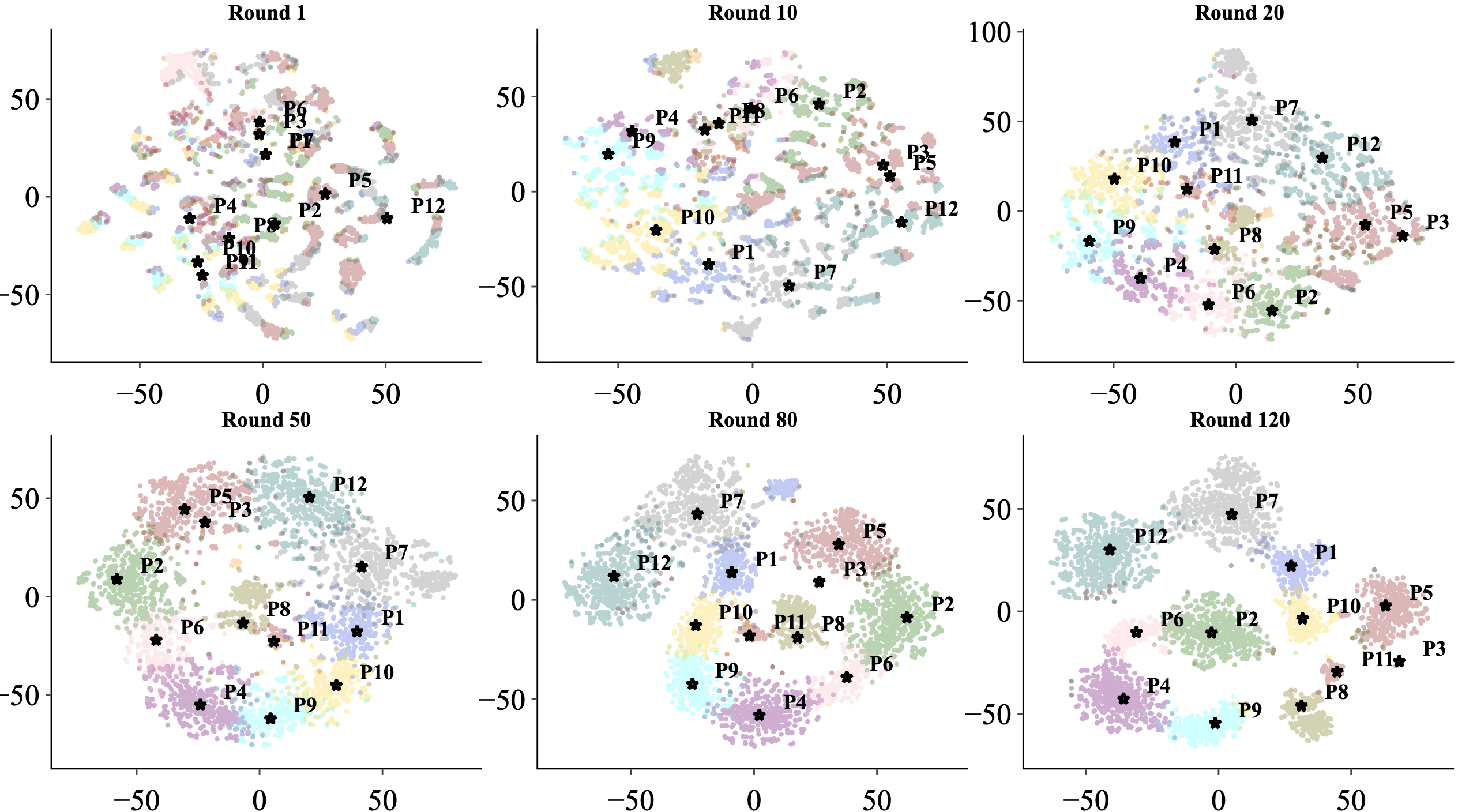}
    \caption{t-SNE visualization of latent representations and learned global prototypes on Dataset~1 using the LSTM backbone.}
    \label{fig:prototype_vis}
\end{figure}
Fig.~\ref{fig:ufedproto_convergence} shows the training and test loss
across the three datasets using the TCN backbone. In all cases, the losses
decrease sharply during the early epochs, followed by smaller changes as
training progresses. The initial fluctuations gradually diminish, and the
test loss remains stable in the later epochs. Dataset~1 stabilizes
relatively early, while Dataset~2 and Dataset~3 exhibit more gradual
convergence. Overall, the results demonstrate stable convergence of uFedProto
across the three datasets.

Fig.~\ref{fig:prototype_vis} illustrates how the latent representations and
global prototypes evolve during training on Dataset~1 with the LSTM backbone. In each global training round, the black star markers labeled P1--P12 represent the 12 global prototypes.
The representations are initially dispersed and overlapping, but progressively
form more structured regions around the learned global prototypes as training
proceeds. This indicates that the global prototypes progressively capture and organize shared representation patterns in the latent space.

{{
To analyze the role of contrastive regularization on prototype separation and mitigating potential prototype collapse, we compare the separation of global prototypes and their associated latent representations across communication rounds with ($\lambda=0.1$) and without ($\lambda=0$) contrastive regularization on Dataset~1 using the LSTM backbone.

\begin{figure}[b]
    \centering
    \begin{subfigure}{0.49\columnwidth}
        \centering
        \includegraphics[width=\linewidth]
        {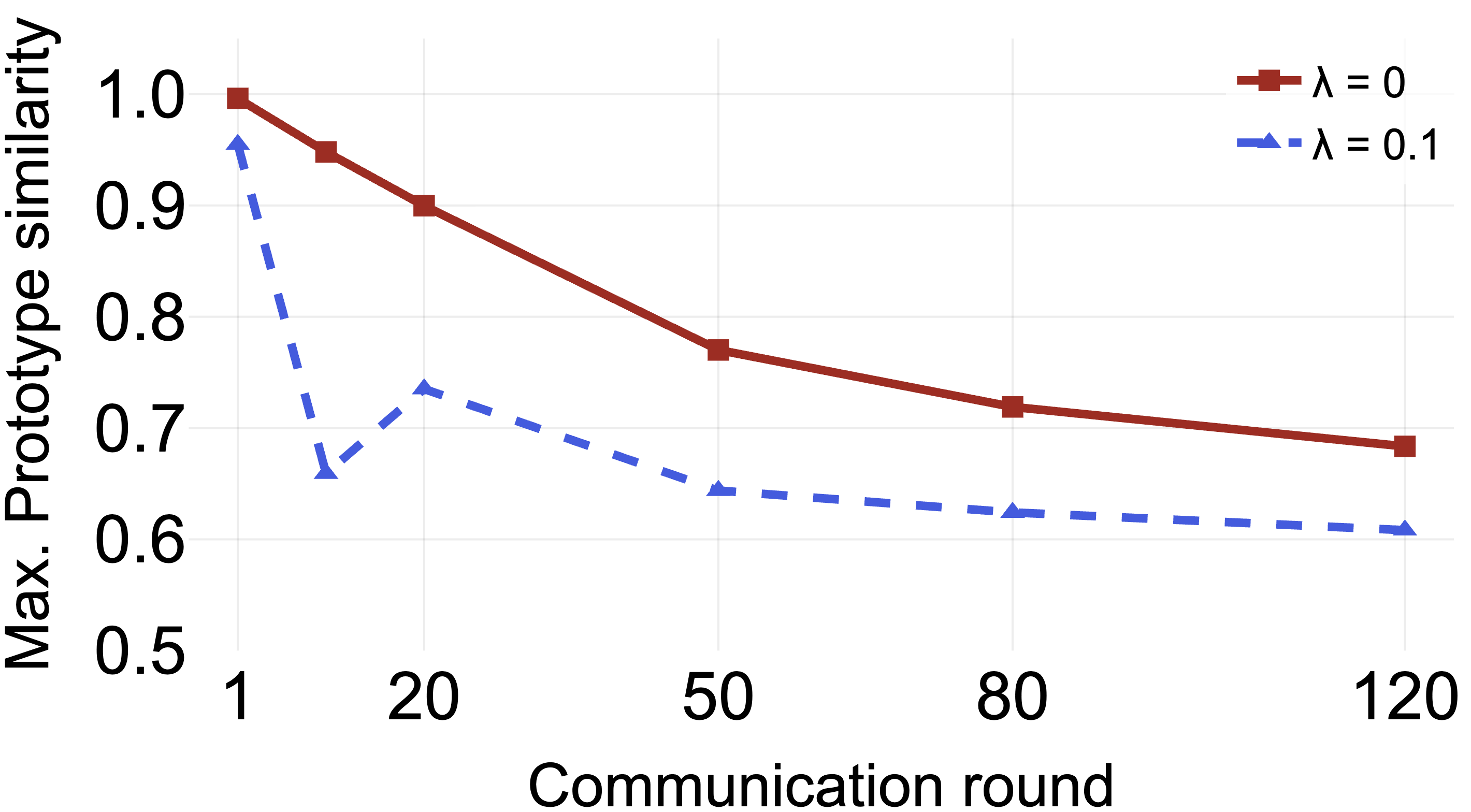}
        \caption{Maximum cosine similarity}
        \label{fig:prototype_similarity}
    \end{subfigure}
    \hfill
    \begin{subfigure}{0.49\columnwidth}
        \centering
        \includegraphics[width=\linewidth]
        {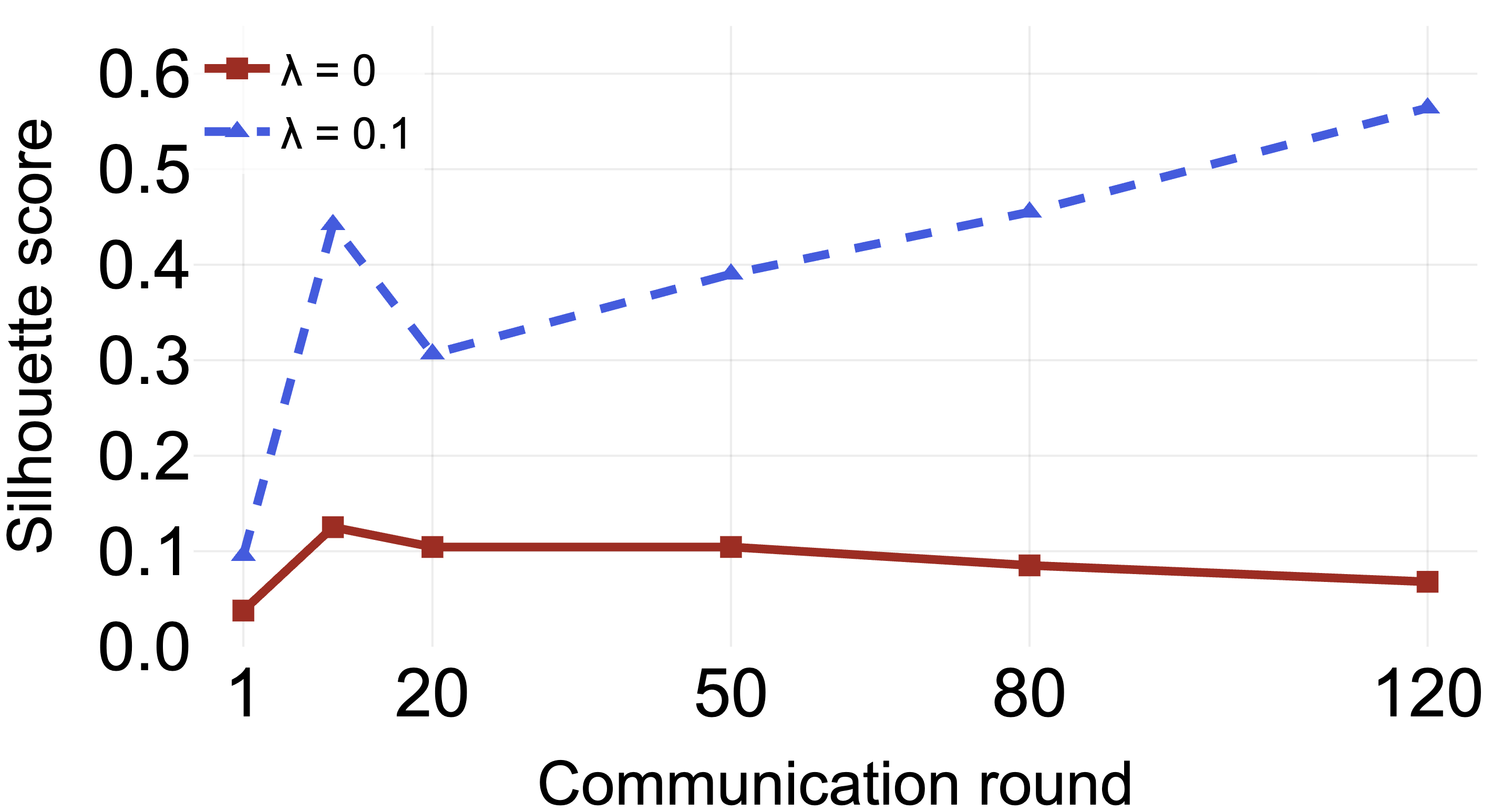}
        \caption{Silhouette score}
        \label{fig:prototype_silhouette}
    \end{subfigure}
    \caption{Prototype similarity and latent representation silhouette scores with and without contrastive regularization.}
    \label{fig:prototype_collapse}
\end{figure}

In Fig.~\ref{fig:prototype_collapse}(a), we compute the cosine  similarity between all distinct pairs of global prototypes and report the maximum value at each communication round. High cosine similarity may indicate redundancy among global prototypes and potential prototype collapse, whereas lower values indicate better prototype separation. Without contrastive regularization, the maximum cosine similarity  remains relatively high during the early communication rounds and gradually decreases as training progresses. In contrast, with contrastive regularization, the maximum cosine  similarity decreases more rapidly during the early communication rounds and remains lower throughout the evaluated rounds, indicating better separation and reduced redundancy among global prototypes.

Furthermore, Fig.~\ref{fig:prototype_collapse}(b) shows 
the silhouette scores of latent representations grouped 
according to their assigned global prototypes. With 
contrastive regularization, the silhouette score generally  increases as training progresses, reaching 0.56 compared to 0.07 without regularization. This indicates that contrastive regularization loss improves the cohesion of latent representations associated with the same global prototype while enhancing the separation between representations associated with different global prototypes. Overall, these results suggest that contrastive regularization promotes prototype and latent representation separation,  potentially mitigating prototype collapse.
}}

\subsection{uFedProto evaluation under model heterogeneity}
FL algorithms typically require all clients to share the identical model architecture, which limits their applicability in real-world scenarios where devices vary widely in computational capacity. A key advantage of uFedProto is its ability to support model heterogeneity, enabling clients to participate in FL even when using smaller models with fewer layers and parameters. 

\begin{figure}[t]
    \centering
    \includegraphics[width=0.9\linewidth]{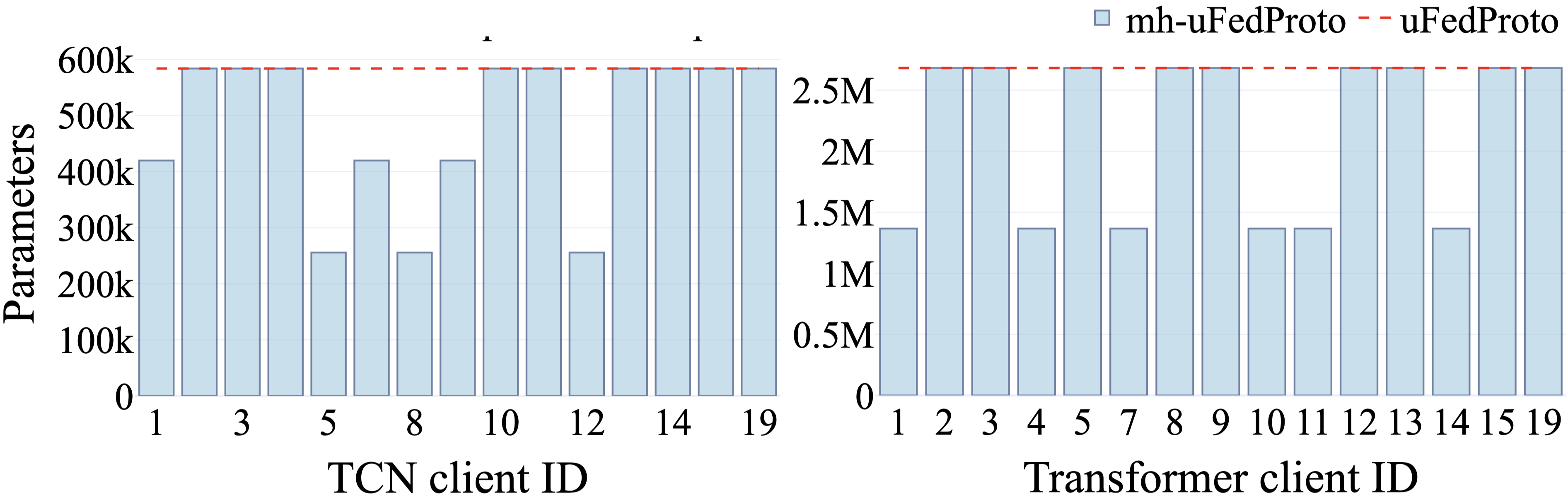}
    \caption{Parameter distribution under model heterogeneity.}
    \label{fig:global_mh}
\end{figure}

To demonstrate uFedProto behaviour under heterogeneous model configurations, we introduce model size variation for the TCN and Transformer backbones on Dataset~1. Specifically, 40\% of the clients are intentionally assigned smaller model architectures as shown in Fig. \ref{fig:global_mh}. For TCN, the number of layers are reduced from 4 layers to either 2 or 3 layers, selected randomly. Similarly for for Transformer, the  encoder layer is reduced from 2 layers to 1 encoder layer. The remaining 60\% of clients retain the full size architecture as selected by the hyperparameter tuning.

Table \ref{tab:ablation_mh_uFedProto} shows the forecasting performance under heterogeneous setup. Compared to uniform uFedProto, mh-uFedProto, representing heterogeneous client models, exhibits a modest performance decrease attributable to reduced client model capacity. Compared with the baseline algorithms in Table~\ref{tab:combined_dataset_results}, mh-uFedProto maintains competitive performance despite its heterogeneous and reduced-parameter client models. This demonstrated uFedProto’s ability to operate under heterogeneous architectures and its suitability for real-world federated environments where uniform model deployment is often impractical.

\begin{table}[t]
\caption{Performance comparison between uFedProto and its model-heterogeneous variant on Dataset~1}
\centering
\setlength{\tabcolsep}{4pt}
\begin{tabular}{lcccccc}
\toprule
\multirow{2}{*}{\textbf{Approach}}
& \multicolumn{3}{c}{\textbf{TCN}}
& \multicolumn{3}{c}{\textbf{Transformer}} \\
\cmidrule(lr){2-4} \cmidrule(lr){5-7}

& MAE & RMSE & SMAPE
& MAE & RMSE & SMAPE \\
\midrule
uFedProto
& 0.12 & 0.15 & 16.43
& 0.16 & 0.19 & 17.61 \\

mh-uFedProto
& 0.14 & 0.19 & 18.83
& 0.19 & 0.21 & 20.11 \\
\bottomrule
\end{tabular}
\label{tab:ablation_mh_uFedProto}
\end{table}

\subsection{Ablation studies and sensitivity analysis}

This subsection analyzes the impact and sensitivity of key uFedProto components.
\subsubsection{Impact of contrastive regularization loss}
Local and global prototype aggregation, finding the closest prototypes, and all network communication are performed in order to compute the contrastive loss. When the contrastive loss is removed, this results in local training where each client trains an individual forecasting model using only its own local data. 
\begin{table}[t]
\caption{Performance comparison between uFedProto and local training across datasets}
\centering
\hspace*{-0.6cm}
\setlength{\tabcolsep}{4pt}
\renewcommand{\arraystretch}{1.05}
\begin{tabular}{lcccccc}
\toprule
\multirow{2}{*}{\textbf{Method}}
& \multicolumn{2}{c}{\textbf{LSTM}}
& \multicolumn{2}{c}{\textbf{TCN}}
& \multicolumn{2}{c}{\textbf{Transformer}} \\
\cmidrule(lr){2-3} \cmidrule(lr){4-5} \cmidrule(lr){6-7}

& RMSE & SMAPE
& RMSE & SMAPE
& RMSE & SMAPE \\
\midrule
\multicolumn{7}{l}{\textbf{Dataset 1}} \\
uFedProto
& 0.17 & 18.61
& 0.15 & 16.43
& 0.19 & 17.61 \\

Local
& 0.21 & 22.78
& 0.19 & 20.87
& 0.22 & 21.56 \\
\midrule
\multicolumn{7}{l}{\textbf{Dataset 2}} \\
uFedProto
& 0.13 & 13.39
& 0.12 & 12.65
& 0.14 & 15.56 \\

Local
& 0.24 & 20.11
& 0.26 & 22.12
& 0.26 & 24.56 \\
\bottomrule
\end{tabular}
\label{tab:lc0-uFedProto_results}
\end{table}

Table~\ref{tab:lc0-uFedProto_results} compares the performance of uFedProto with local training on Dataset~1 and Dataset~2. Across both datasets and all backbone architectures, uFedProto consistently achieves lower RMSE and SMAPE compared with local training. This demonstrates that the contrastive regularization loss, along with the prototype aggregation and exchange it requires, improves forecasting performance by aligning local embeddings with the shared global prototypes. The performance gap is especially clear on Dataset~2, where uFedProto substantially reduces the error across LSTM, TCN, and Transformer models. These results confirm that contrastive regularization is an important component of uFedProto, enabling more effective knowledge sharing and more stable representation learning across heterogeneous clients.

\subsubsection{Impact of the number of prototypes ($K$)}
\begin{figure}[b]
    \centering
    \begin{subfigure}{0.48\columnwidth}
        \centering
        \includegraphics[width=0.9\linewidth]{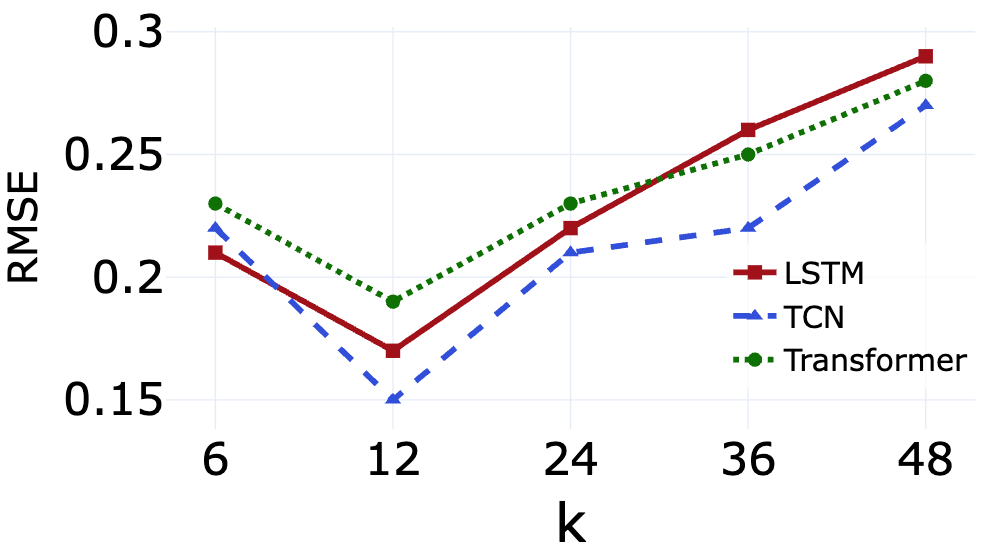}
    \end{subfigure}
    \hfill
    \begin{subfigure}{0.48\columnwidth}
        \centering
        \includegraphics[width=0.9\linewidth]{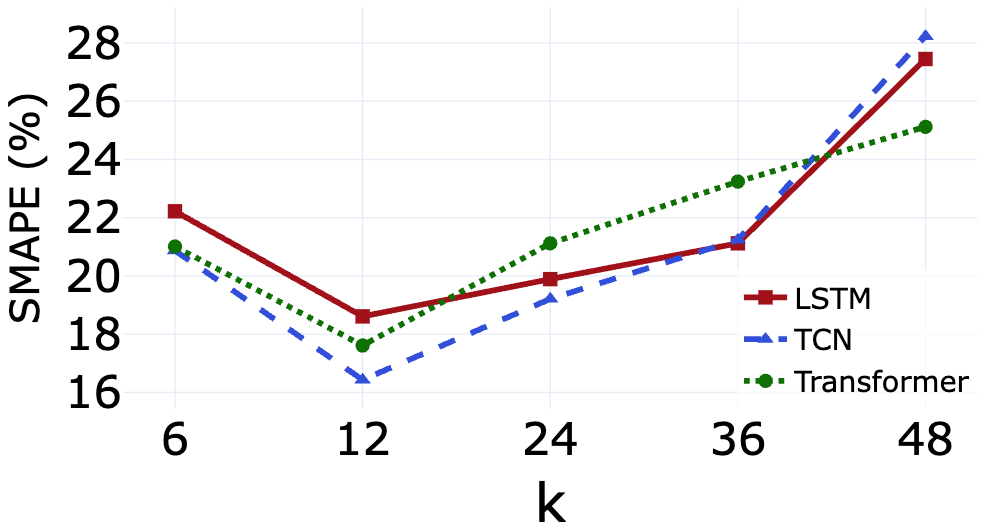}
    \end{subfigure}
    \caption{Model performance across different K values.}
    \label{fig:global-kvalue}
\end{figure}

Fig.~\ref{fig:global-kvalue} shows the impact of varying the number of prototypes $K$ on Dataset~1. The number of prototypes \(K\) controls the granularity of the shared latent representation. A small \(K\) groups more diverse representations under the same prototype, while a large \(K\) reduces the number of samples supporting each prototype. Therefore, \(K\) balances representation granularity and prototype reliability and is selected according to the underlying client distributions. All three backbone models achieve their lowest RMSE and SMAPE at $K=12$, while both smaller ($K=6$) and larger ($K\geq 24$) values lead to reduced performance. This indicates that an appropriate number of prototypes is essential for capturing shared structure. These results highlight the importance of tuning $K$ to the level of client variability in the federated system.

\subsubsection{Impact of contrastive regularization loss weight $\lambda$}

\begin{figure}[t]
    \centering
    \begin{subfigure}{0.48\columnwidth}
        \centering
        \includegraphics[width=\linewidth]{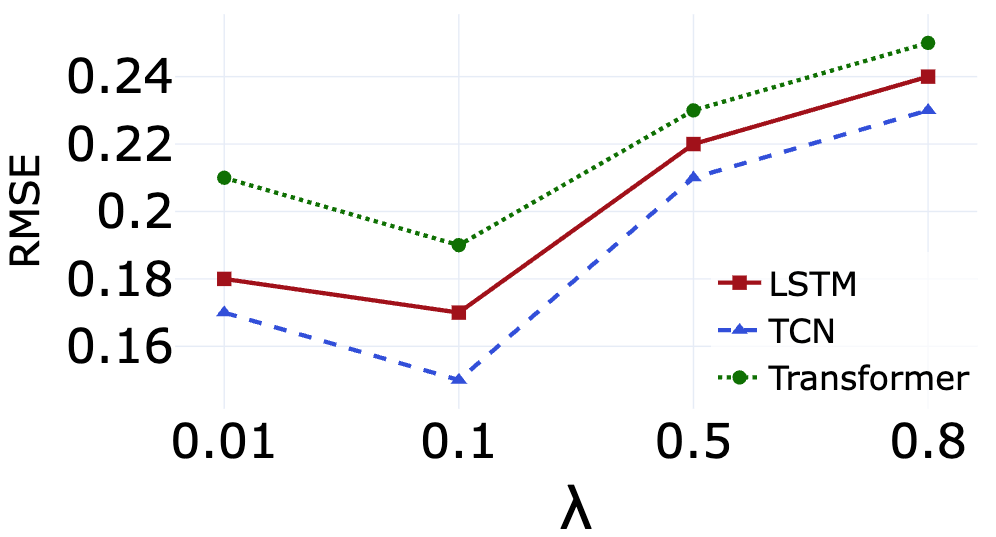}
    \end{subfigure}
    \hfill
    \begin{subfigure}{0.48\columnwidth}
        \centering
        \includegraphics[width=\linewidth]{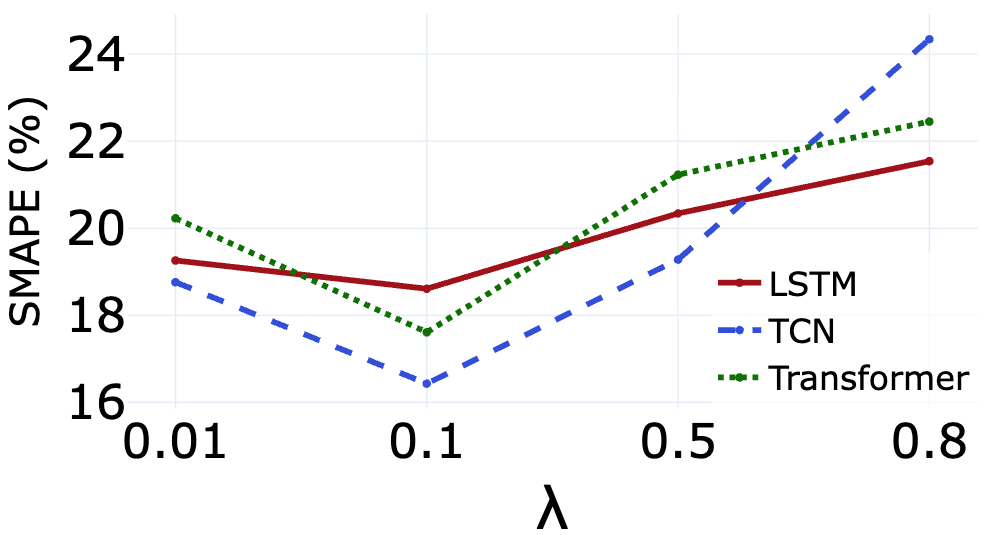}
    \end{subfigure}
    \caption{Model performance across different $\lambda$ values.}
    \label{fig:global}
\end{figure}

Fig.~\ref{fig:global} analyzes the impact of the contrastive regularization loss weight $\lambda$ on Dataset~1. Across all architectures, performance improves as $\lambda$ increases from 0.01 to 0.1, indicating that moderate contrastive regularization strengthens prototype alignment and stabilizes representation learning under non-IID data. However, larger values ($\lambda \geq 0.5$) consistently degrade both RMSE and SMAPE, showing that excessive weighting over-constrains the embeddings and limits the model’s ability to fit local consumption patterns. Overall, $\lambda = 0.1$ provides the best balance between supervised prediction and prototype regularization for all models, highlighting the importance of appropriately tuning $\lambda$ to ensure global prototype alignment.

\section{Discussion}\label{sec:discussion}

The experimental results demonstrate that uFedProto consistently outperforms existing FL approaches for energy load forecasting. As shown in Table~\ref{tab:combined_dataset_results}and Table~\ref{tab:dataset3_results}, uFedProto achieves lower forecasting error than FedAvg, FedProx, FedBN, MOON, DFA, and SCAFFOLD under non-IID data distributions. These performance gains are consistently observed across LSTM, TCN, and Transformer models, indicating that the proposed method generalizes well across different backbone architectures. 

The performance improvements of uFedProto arise from its prototype guided representation alignment. Rather than enforcing global model consistency through parameter averaging, uFedProto aligns local latent representations with shared global prototypes, effectively mitigating client drift caused by heterogeneous data distributions. The ablation studies further confirm the importance of contrastive regularization loss and the importance of prototype alignment in uFedProto. As shown in Table~\ref{tab:lc0-uFedProto_results}, removing the contrastive regularization loss term ($L_c = 0$) leads to substantial degradation in forecasting performance across all models and both datasets.

Beyond performance gains, uFedProto offers substantial communication efficiency for practical FL deployments. As shown in Table~\ref{tab:algorithm_comparison_reduction}, baseline methods incur high overhead by transmitting full model parameters each round, whereas uFedProto exchanges only compact prototype vectors. This leads to an approximately 98\% reduction in total communication cost across all architectures while maintaining strong forecasting performance. This communication efficient design supports sustainable edge deployment by reducing network burden and enabling communication constrained devices to participate meaningfully in FL-based energy forecasting.

\begin{table*}[t]
\caption{Comparison of communication efficiency, with parameters reported in thousands (K) or millions (M).}
\centering
\setlength{\tabcolsep}{4.1pt}
\begin{tabular}{lcccccccccccc}
\toprule
\multirow{2}{*}{\textbf{Algorithm}}
& \multicolumn{4}{c}{\textbf{LSTM}}
& \multicolumn{4}{c}{\textbf{TCN}}
& \multicolumn{4}{c}{\textbf{Transformer}} \\
\cmidrule(lr){2-5} \cmidrule(lr){6-9} \cmidrule(lr){10-13}

& Params & Conv. Round & Total & Red.(\%)
& Params & Conv. Round & Total & Red.(\%)
& Params & Conv. Round & Total & Red.(\%) \\
\midrule
FedAvg
& 278K & 60  & 16M  & 98.53
& 583K & 120 & 70M  & 99.67
& 2.6M & 150 & 402M & 99.91 \\

FedProx
& 278K & 55  & 15M  & 98.40
& 583K & 80  & 46M  & 99.51
& 2.6M & 120 & 321M & 99.89 \\

FedBN
& 278K & 50  & 13M  & 98.24
& 583K & 100 & 58M  & 99.61
& 2.6M & 110 & 294M & 99.88 \\

MOON
& 278K & 50  & 13M  & 98.24
& 583K & 80  & 46M  & 99.51
& 2.6M & 150 & 402M & 99.91 \\

SCAFFOLD
& 278K & 55  & 15M  & 98.40
& 583K & 80  & 46M  & 99.51
& 2.6M & 150 & 402M & 99.91 \\

DFA
& 278K & 55  & 15M  & 98.40
& 583K & 80  & 46M  & 99.51
& 2.6M & 150 & 402M & 99.91 \\

uFedProto
& 3K   & 80  & 0.24M & --
& 1.5K & 150 & 0.23M & --
& 3K   & 120 & 0.37M & -- \\
\bottomrule
\end{tabular}
\label{tab:algorithm_comparison_reduction}
\end{table*}

Another advantage of uFedProto is its ability to support heterogeneous client models. Since uFedProto exchanges prototype representations rather than directly aggregating model parameters, clients are not required to use identical architectures. This allows resource constrained clients to employ smaller local models while still contributing prototype-level knowledge. uFedProto is also compatible with a lightweight common feature extractor architecture and personalized prediction heads, provided that the extracted representations share the same latent dimension required for prototype alignment. The specific
model configuration would depend on the architecture and computational
capabilities of each client, and evaluation of this configuration is needed once target device constraints and application requirements are specified for a given deployment.

Despite these advantages, uFedProto introduces additional
computation for prototype alignment and maintenance. For each latent
representation of dimension $d$, comparison with $K$ global prototypes
requires $\mathcal{O}(Kd)$ operations. Moreover, after local training,
uFedProto performs one additional forward pass over the local dataset to
recompute latent representations and construct the local prototypes.
For a client with $m_i$ samples, prototype assignment and accumulation
therefore require approximately $\mathcal{O}(m_iKd)$ operations, in
addition to the encoder forward-pass cost. Server-side prototype
aggregation requires $\mathcal{O}(N_cKd)$ operations, where $N_c$ is number of clients. These additional computational costs traded for improved forecasting performance and substantially lower communication costs compared with full model parameter exchange.

One limitation of uFedProto is the need to tune the number of prototypes $K$. In our experiments, the optimal number of prototypes was $K=12$ for Dataset~1 and Dataset~3, while a larger value of $K=36$ was optimal for Dataset~2. Since repeated tuning of \(K\) may introduce additional deployment overhead, future work will explore adaptive split and merge strategies that adjust the number of prototypes during training based on prototype usage and similarity. Additionally, uFedProto may be less effective for clients with extremely limited local data.

Moreover, the evaluation under model heterogeneity (Table~\ref{tab:ablation_mh_uFedProto} and Fig.~\ref{fig:global_mh}) demonstrates that uFedProto remains effective even when clients employ heterogeneous and reduced-capacity models, highlighting its suitability for realistic federated environments where client devices vary widely in computational resources and model capacity.

Prototype exchange in uFedProto does not provide a formal privacy guarantee or necessarily stronger privacy than conventional FedAvg. Local
prototypes are aggregates of latent representations and may retain statistical information about the underlying client distribution. Similarly, the prototype counts \(|D_{i,k}|\) provide aggregate information similar to the client sample counts commonly used for weighted aggregation in FedAvg. Thus, as with conventional FL approaches, the exchanged information is derived from local
data and does not by itself provide a formal privacy guarantee. Established privacy preserving techniques developed for FL, including secure aggregation~\cite{bonawitz2017practical} and differential privacy~\cite{wei2020federated}, can be incorporated into uFedProto as complementary mechanisms.

\section{Conclusion}\label{sec:conclusion}
This paper proposed uFedProto, a federated energy load forecasting approach
with unsupervised prototype learning under non-IID data distributions. Unlike existing federated prototype learning methods that are primarily designed for classification tasks, uFedProto extends federated prototype learning to regression settings by learning global prototypes in an unsupervised manner and aligning local representations through contrastive regularization loss.

Extensive experiments on three real world energy usage datasets demonstrate that uFedProto outperforms state-of-the-art FL models across multiple backbone architectures and across all evaluation metrics. The results show that global prototype guided representation alignment addresses data heterogeneity in FL while generalizing well across backbone architectures. Moreover, uFedProto remains effective under model heterogeneity, enabling collaboration among diverse and resource-constrained clients, which is essential for real-world FL deployments. Ablation studies further confirm the importance of contrastive regularization loss and global prototype alignment in achieving stable and robust performance improvement.

Future work will explore adaptive prototype selection, investigate prototype
utilization and potential prototype collapse, compare alternative
prototype learning strategies including soft assignment, fixed and adaptive
prototype updates, and weighted and unweighted prototype aggregation, evaluate end to end deployment latency under realistic federated environment, and conduct further evaluations
on a broader range of datasets. Moreover,
formal privacy analysis and evaluation will be investigated in future work.

\bibliographystyle{IEEEtran}
\bibliography{IEEEabrv, reference}
\makeatletter

\def\@IEEEBIOskipN{0.5\baselineskip}

\expandafter\patchcmd\csname\string\IEEEbiography\endcsname
  {\vskip \@IEEEBIOskipN plus 1fil minus 0\baselineskip}
  {\vskip \@IEEEBIOskipN}
  {}{}

\makeatother
\section{BIOGRAPHY SECTION}
\begin{IEEEbiography}
[{\includegraphics[width=1in,height=1.25in,clip,keepaspectratio]{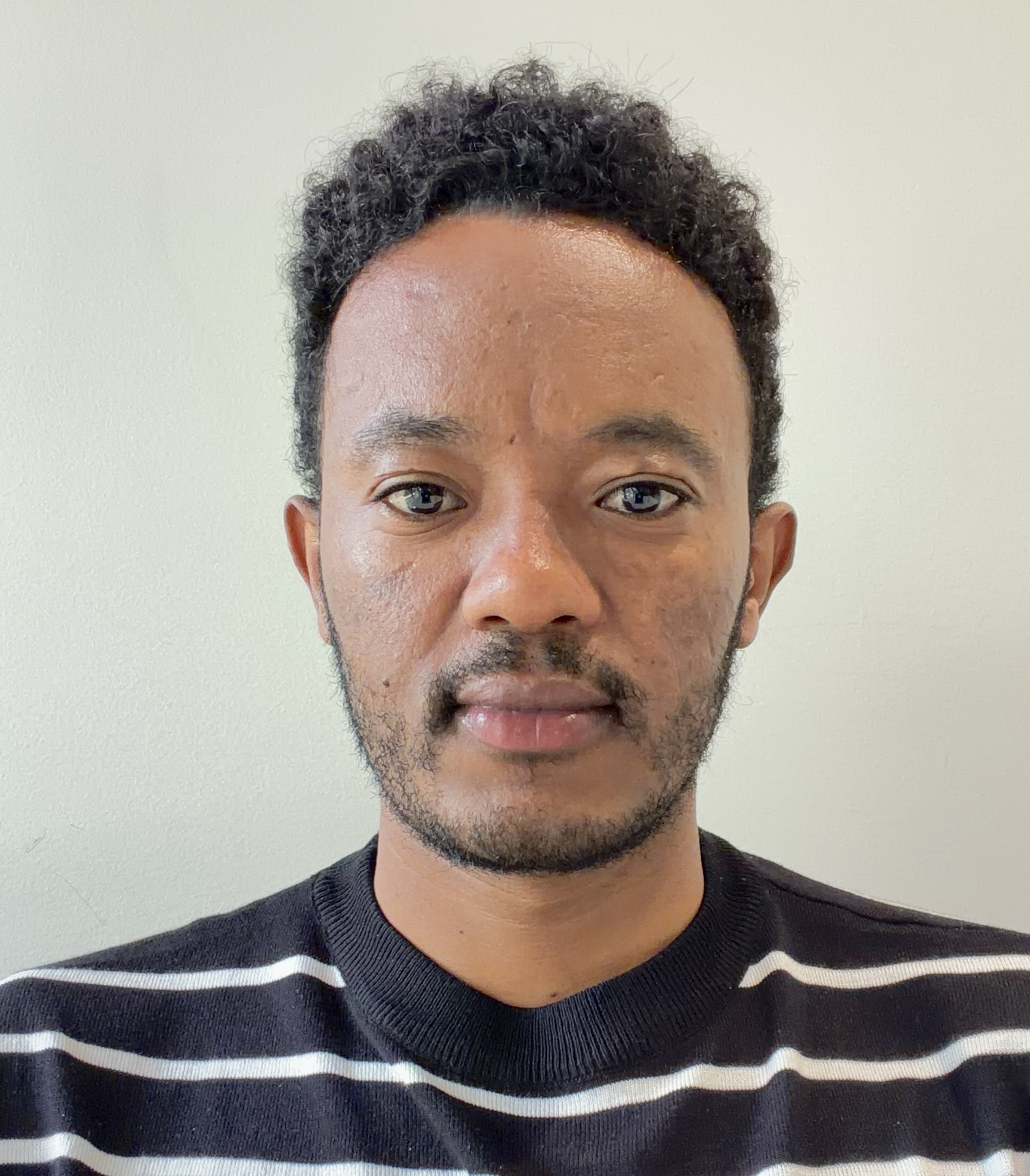}}]{Yohannis Kifle Telila}
is a PhD candidate in the Department of Electrical and Computer Engineering at Western University, Canada. He received his B.Sc. degree in Computer Science from Addis Ababa University, Ethiopia, and his M.Sc. degree in Computer Science with a specialization in Artificial Intelligence from the University of Pisa, Italy. His research interests include adversarial machine learning, representation learning, federated learning, and energy load forecasting. He also has industry experience as a machine learning engineer, focusing on trustworthy large language model applications, retrieval augmented generation and scalable machine learning systems.
\end{IEEEbiography}

\begin{IEEEbiography}[{\includegraphics[width=1in,height=1.25in,clip,keepaspectratio]{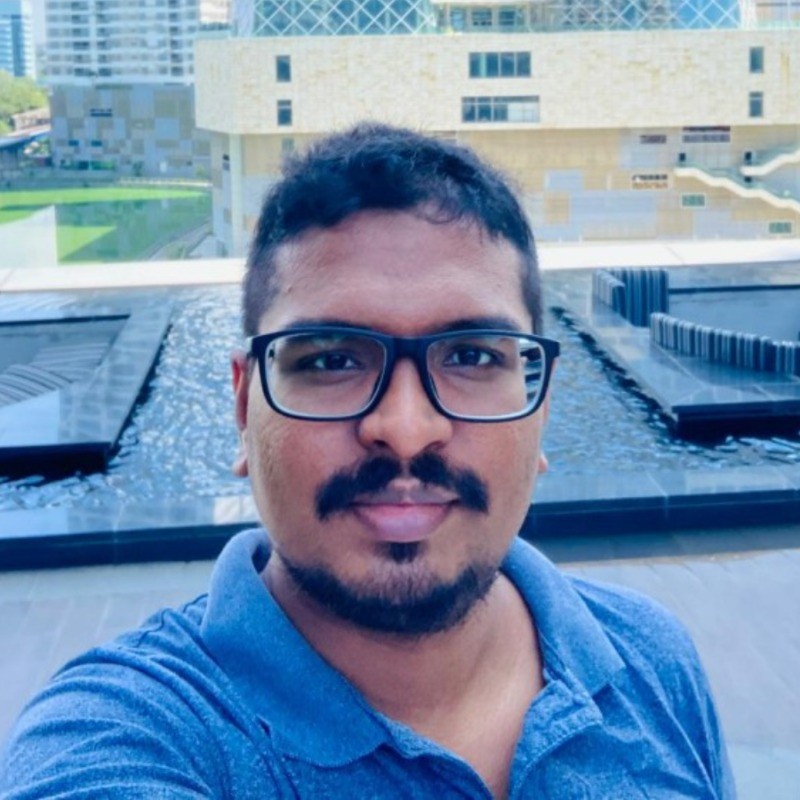}}]{Dumindu Tissera}
is a co-founder at Rumi Labs, Inc. He served as a Postdoctoral Associate at Western University, Canada. He received his B.Sc. Eng. degree in Electronics and Telecommunication Engineering from the University of Moratuwa, Sri Lanka, and his Ph.D. degree from the same university, with research focused on deep learning, computer vision, and clustering. His research interests include machine learning, deep learning, computer vision, federated learning, signal processing, and deep clustering.
\end{IEEEbiography}

\begin{IEEEbiography}[{\includegraphics[width=1in,height=1.25in,clip,keepaspectratio]{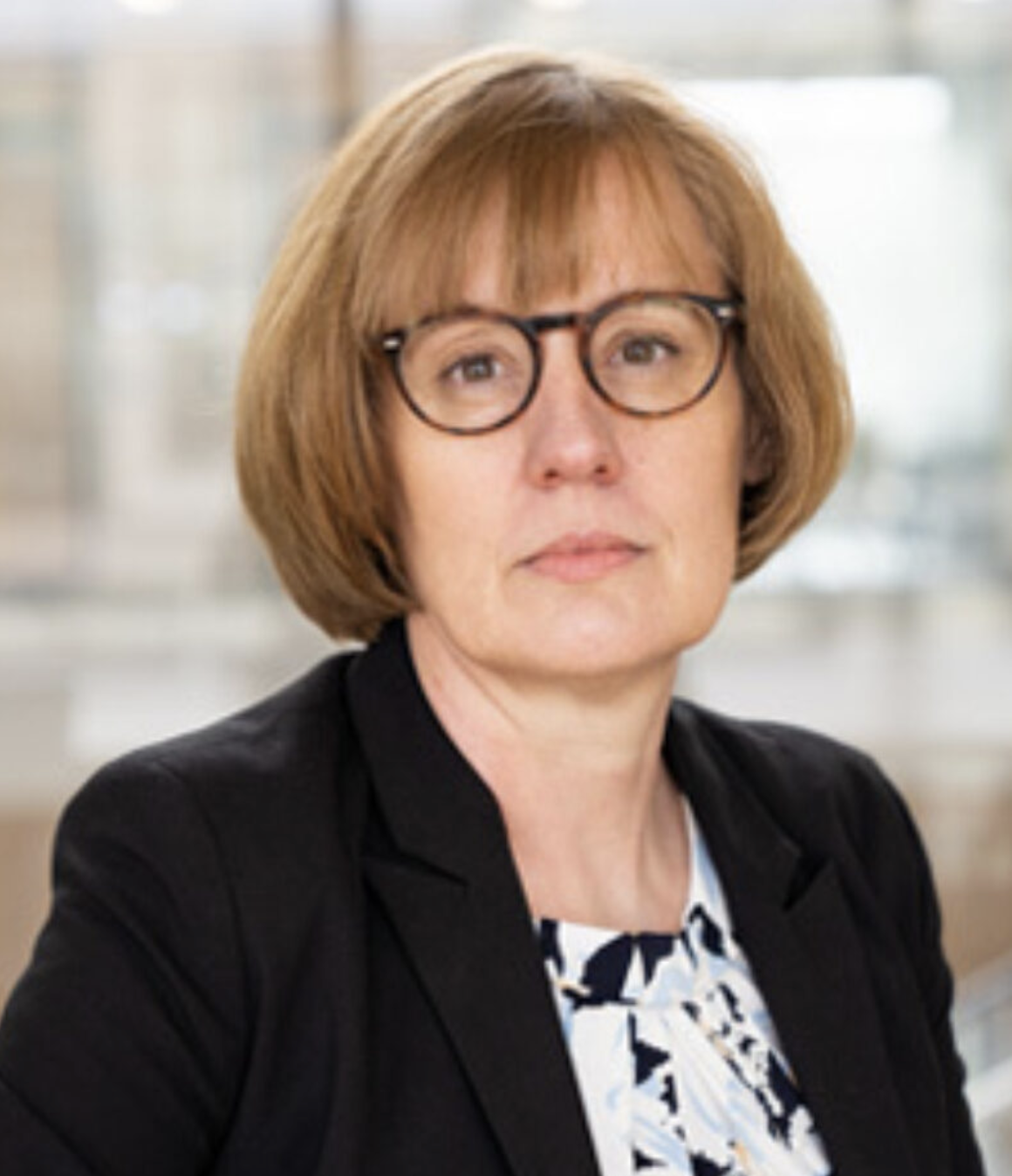}}]{Katarina Grolinger (M’11-SM’24)}
is an Associate Professor of software engineering in the Department of Electrical and Computer Engineering at Western University, Canada, Canada Research Chair in Engineering Applications of Machine Learning, and a faculty affiliate at Vector institute for AI. Dr. Grolinger received the BSc and MSc degrees in mechanical engineering from the University of Zagreb, Croatia, and the M.Eng. and PhD degrees in software engineering from Western University, London, Canada. She has been involved in the software engineering area in academia and industry, for over 25 years. Her research interests include machine learning, sensor data analytics, data management, and IoT.
\end{IEEEbiography}

\clearpage
\setcounter{section}{0}
\setcounter{equation}{0}
\setcounter{table}{0}
\setcounter{figure}{0}

\renewcommand{\theequation}{S\arabic{equation}}
\renewcommand{\thetable}{S\arabic{table}}
\renewcommand{\thefigure}{S\arabic{figure}}

\twocolumn[
\begin{center}
    {\LARGE\bfseries Supplementary Material for uFedProto}
\end{center}
\vspace{0.5cm}
]

\section{Proof of Theorem 2}
\label{appendix:T2}

Following the notation in the main manuscript, we prove  Theorem~2 by analyzing the change in the local objective  over one communication round. Since each communication 
round consists of local model optimization followed by  global prototype aggregation, we first examine the change  in the local objective during local model optimization and 
then establish an upper bound on the change due to global  prototype aggregation. The local objective of client $i$ over its local dataset $D_i$ is given by:

\begin{equation}
\begin{aligned}
F_i(\boldsymbol{\theta}_i,\mathbf{P}^{(g)})
=
\frac{1}{m_i}\sum_{j=1}^{m_i}
\Big[
\mathcal{L}_S(\mathbf{X}_j,\mathbf{y}_j)
+\lambda\mathcal{L}_C(\mathbf{X}_j)
\Big],
\end{aligned}
\label{eq:local_objective}
\end{equation}

\noindent where $\boldsymbol{\theta}_i=(\boldsymbol{\omega}_i,
\boldsymbol{\nu}_i)$ denotes the local model parameters,
$m_i$ is the number of samples at client $i$, $\mathcal{L}_S$ is the supervised forecasting
loss, and $\mathcal{L}_C$ is the contrastive regularization
loss. We denote the local objective at the beginning of
communication round $t$ as:

\begin{equation}
F_i^{(t)}
=
F_i(\boldsymbol{\theta}_i^{(t)},\mathbf{P}^{(g,t)}).
\label{eq:round_objective}
\end{equation}

\noindent\textbf{1) Local Model Optimization:}\\
During local model optimization, the global prototypes
remain fixed. Using the definition of $\Delta_i^{(t)}$
in Eq.~(21), the change in local objective after local
training can be expressed as:

\begin{equation}
\begin{aligned}
&F_i(\boldsymbol{\theta}_i^{(t+1)},\mathbf{P}^{(g,t)})
=F_i(\boldsymbol{\theta}_i^{(t)},\mathbf{P}^{(g,t)})
-\Delta_i^{(t)}.
\end{aligned}
\label{eq:client_objective_variation}
\end{equation}

\noindent\textbf{2) Effect of Global Prototype Aggregation:}\\
With the local model parameters fixed, the change in the
local objective due to global prototype aggregation follows
from~\eqref{eq:local_objective} as

\begin{equation}
\begin{aligned}
&F_i(\boldsymbol{\theta}_i^{(t+1)},\mathbf{P}^{(g,t+1)})
-F_i(\boldsymbol{\theta}_i^{(t+1)},\mathbf{P}^{(g,t)})\\
&=
\frac{1}{m_i}\sum_{j=1}^{m_i}
\Big[
\mathcal{L}_S(\mathbf{X}_j,\mathbf{y}_j)
+\lambda\mathcal{L}_C^{(t+1)}(\mathbf{X}_j)
\Big]\\
&\quad-
\frac{1}{m_i}\sum_{j=1}^{m_i}
\Big[
\mathcal{L}_S(\mathbf{X}_j,\mathbf{y}_j)
+\lambda\mathcal{L}_C^{(t)}(\mathbf{X}_j)
\Big],
\end{aligned}
\end{equation}

\noindent where $\mathcal{L}_C^{(t)}(\mathbf{X}_j)$ and
$\mathcal{L}_C^{(t+1)}(\mathbf{X}_j)$ denote the contrastive
regularization losses before and after global prototype
aggregation, respectively, evaluated using the same
local model parameters obtained after local training. Since the local model parameters remain fixed during
global prototype aggregation, the supervised forecasting
loss remains unchanged. Therefore, the supervised
forecasting loss terms cancel out, giving:

\begin{equation}
\begin{aligned}
&F_i(\boldsymbol{\theta}_i^{(t+1)},\mathbf{P}^{(g,t+1)})
-F_i(\boldsymbol{\theta}_i^{(t+1)},\mathbf{P}^{(g,t)})\\
&=
\frac{\lambda}{m_i}
\sum_{j=1}^{m_i}
\left[
\mathcal{L}_C^{(t+1)}(\mathbf{X}_j)
-
\mathcal{L}_C^{(t)}(\mathbf{X}_j)
\right].
\end{aligned}
\label{eq:server_objective_change}
\end{equation}

\noindent Therefore, to establish an upper bound on the
change in the local objective introduced by global
prototype aggregation, it is sufficient to bound the
change in the contrastive regularization loss.

\noindent\textbf{3) Bound on the Contrastive Regularization Loss:}\\
We first bound the change in cosine similarity during global
prototype aggregation. Let $\mathbf{z}_j$ denote the unit normalized latent
representation obtained after local training, and let
$\mathbf{p}_k^{(g,t)}$ and $\mathbf{p}_k^{(g,t+1)}$
denote the unit normalized $k$-th global prototype before
and after aggregation, respectively. The cosine similarities before and after
global prototype aggregation are given by

\begin{equation}
\begin{aligned}
s_{j,k}^{(t)}
&=
\mathbf{z}_j^\top
\mathbf{p}_k^{(g,t)},\\
s_{j,k}^{(t+1)}
&=
\mathbf{z}_j^\top
\mathbf{p}_k^{(g,t+1)}.
\end{aligned}
\label{eq:cosine_similarity_notation}
\end{equation}

\noindent Since $\mathbf{z}_j$ remains fixed, using the
distributive property of the inner product and applying
the Cauchy--Schwarz inequality, $|\mathbf{a}^{\top}\mathbf{b}|
\leq \|\mathbf{a}\|_2\|\mathbf{b}\|_2$, yields

\begin{equation}
\begin{aligned}
&\left|s_{j,k}^{(t+1)}-s_{j,k}^{(t)}\right|\\
&=
\left|
\mathbf{z}_j^\top
\left(
\mathbf{p}_k^{(g,t+1)}
-
\mathbf{p}_k^{(g,t)}
\right)
\right|\\
&\leq
\|\mathbf{z}_j\|_2
\left\|
\mathbf{p}_k^{(g,t+1)}
-
\mathbf{p}_k^{(g,t)}
\right\|_2\\
&\leq \delta_t,
\end{aligned}
\label{eq:cosine_similarity_variation}
\end{equation}

\noindent Given $\|\mathbf{z}_j\|_2=1$, and $\delta_t$, 
as defined in Eq.~(22), represents the maximum change in 
the normalized global prototypes during aggregation. Thus, the absolute change in cosine similarity between  a sample's latent representation and any global prototype 
before and after aggregation is bounded above by $\delta_t$. Using the absolute value property
$|a|\leq b \iff -b\leq a\leq b$,
Eq.~\eqref{eq:cosine_similarity_variation} can be expressed as

\begin{equation}
s_{j,k}^{(t)}-\delta_t
\leq s_{j,k}^{(t+1)}
\leq s_{j,k}^{(t)}+\delta_t.
\label{eq:cosine_similarity_interval}
\end{equation}

\noindent Having bounded the change in cosine similarity in Eq.~\eqref{eq:cosine_similarity_variation}, we now
examine its effect on the contrastive regularization
loss. Recall that the contrastive regularization loss
for sample $\mathbf{X}_j$ is defined as

\begin{equation}
\mathcal{L}_C(\mathbf{X}_j)
=
-\log
\frac{
\exp\left(
\mathbf{z}_j^\top
\mathbf{p}_{k_j^*}^{(g)}/\tau
\right)
}{
\sum_{k=1}^{K}
\exp\left(
\mathbf{z}_j^\top
\mathbf{p}_k^{(g)}/\tau
\right)
},
\label{eq:contrastive_regularization_loss}
\end{equation}

\noindent where $k_j^*$ denotes the index of the closest
global prototype to the latent representation
$\mathbf{z}_j$. This index is determined by maximizing
the cosine similarity as

\begin{equation}
k_j^*
=
\arg\max_{k\in\{1,\dots,K\}}
\mathbf{z}_j^\top\mathbf{p}_k^{(g)}.
\label{eq:prototype_assignment}
\end{equation}

\noindent Therefore, the cosine similarity between the
latent representation and its closest global prototype
can be expressed as

\begin{equation}
\mathbf{z}_j^\top\mathbf{p}_{k_j^*}^{(g)}
=
\max_{1\leq k\leq K}
\mathbf{z}_j^\top\mathbf{p}_k^{(g)}.
\label{eq:maximum_cosine_similarity}
\end{equation}

\noindent Using this relation, the cosine similarity
notation in~\eqref{eq:cosine_similarity_notation}, and
the logarithmic identities
$-\log(a/b)=\log b-\log a$ and $\log(e^x)=x$,
the contrastive regularization loss before and after
global prototype aggregation can be expressed as

\begin{equation}
\mathcal{L}_C^{(t)}(\mathbf{X}_j)
=
\log\sum_{k=1}^{K}e^{s_{j,k}^{(t)}/\tau}
-
\frac{\max_k s_{j,k}^{(t)}}{\tau},
\label{eq:contrastive_loss_before}
\end{equation}

\begin{equation}
\mathcal{L}_C^{(t+1)}(\mathbf{X}_j)
=
\log\sum_{k=1}^{K}e^{s_{j,k}^{(t+1)}/\tau}
-
\frac{\max_k s_{j,k}^{(t+1)}}{\tau}.
\label{eq:contrastive_loss_after}
\end{equation}

\noindent Subtracting~\eqref{eq:contrastive_loss_before}
from~\eqref{eq:contrastive_loss_after} and grouping the
logarithmic terms and the maximum similarity terms gives

\begin{equation}
\begin{aligned}
&\mathcal{L}_C^{(t+1)}(\mathbf{X}_j)
-
\mathcal{L}_C^{(t)}(\mathbf{X}_j)\\
&=
\left(
\log\sum_{k=1}^{K}e^{s_{j,k}^{(t+1)}/\tau}
-
\log\sum_{k=1}^{K}e^{s_{j,k}^{(t)}/\tau}
\right)\\
&\quad-
\left(
\frac{\max_k s_{j,k}^{(t+1)}}{\tau}
-
\frac{\max_k s_{j,k}^{(t)}}{\tau}
\right).
\end{aligned}
\label{eq:contrastive_loss_change}
\end{equation}

\noindent Taking the absolute value on both sides and
applying the triangle inequality, $|a-b|\leq |a|+|b|$, 
yields


\begin{equation}
\begin{aligned}
&\left|
\mathcal{L}_C^{(t+1)}(\mathbf{X}_j)
-
\mathcal{L}_C^{(t)}(\mathbf{X}_j)
\right|\\
&\leq
\underbrace{
\left|
\log\sum_{k=1}^{K}e^{s_{j,k}^{(t+1)}/\tau}
-
\log\sum_{k=1}^{K}e^{s_{j,k}^{(t)}/\tau}
\right|
}_{\text{Term 1}}\\
&\quad+
\underbrace{
\left|
\frac{\max_k s_{j,k}^{(t+1)}}{\tau}
-
\frac{\max_k s_{j,k}^{(t)}}{\tau}
\right|
}_{\text{Term 2}}.
\end{aligned}
\label{eq:contrastive_loss_difference}
\end{equation}

\noindent We now bound Term 1 and Term 2 separately using
the cosine similarity bound established
in~\eqref{eq:cosine_similarity_interval}.

\noindent\textit{\textbf{Upper bound on Term 1:}}
To bound Term 1, we divide
\eqref{eq:cosine_similarity_interval} by $\tau>0$,
apply the exponential function, which preserves the
direction of the inequality, and use the identity
$e^{a+b}=e^ae^b$, giving

\begin{equation}
e^{-\delta_t/\tau}e^{s_{j,k}^{(t)}/\tau}
\leq e^{s_{j,k}^{(t+1)}/\tau}
\leq e^{\delta_t/\tau}e^{s_{j,k}^{(t)}/\tau}.
\label{eq:exponential_similarity_bound}
\end{equation}

\noindent Since Term 1 involves the sum of exponential
similarities over all $K$ global prototypes, we sum
the above inequality over $k$ and factor out the terms
independent of $k$, yielding

\begin{equation}
\begin{aligned}
e^{-\delta_t/\tau}\sum_{k=1}^{K}e^{s_{j,k}^{(t)}/\tau}
&\leq
\sum_{k=1}^{K}e^{s_{j,k}^{(t+1)}/\tau}\\
&\leq
e^{\delta_t/\tau}\sum_{k=1}^{K}e^{s_{j,k}^{(t)}/\tau}.
\end{aligned}
\label{eq:exponential_sum_bound}
\end{equation}

\noindent Dividing all sides by the positive term
$\sum_{k=1}^{K}e^{s_{j,k}^{(t)}/\tau}$ gives

\begin{equation}
e^{-\delta_t/\tau}
\leq
\frac{
\sum_{k=1}^{K}e^{s_{j,k}^{(t+1)}/\tau}
}{
\sum_{k=1}^{K}e^{s_{j,k}^{(t)}/\tau}
}
\leq
e^{\delta_t/\tau}.
\end{equation}

\noindent Taking the natural logarithm, which preserves
the direction of the inequality, and applying the
logarithmic identity $\log(a/b)=\log a-\log b$ yields

\begin{equation}
\begin{aligned}
-\frac{\delta_t}{\tau}
&\leq
\log\sum_{k=1}^{K}e^{s_{j,k}^{(t+1)}/\tau}
-
\log\sum_{k=1}^{K}e^{s_{j,k}^{(t)}/\tau}\\
&\leq
\frac{\delta_t}{\tau}.
\end{aligned}
\end{equation}

\noindent Expressing this inequality in absolute value
form gives

\begin{equation}
\left|
\log\sum_{k=1}^{K}e^{s_{j,k}^{(t+1)}/\tau}
-
\log\sum_{k=1}^{K}e^{s_{j,k}^{(t)}/\tau}
\right|
\leq
\frac{\delta_t}{\tau}.
\label{eq:log_sum_exp_bound}
\end{equation}

\noindent Thus, Term 1
in~\eqref{eq:contrastive_loss_difference} is bounded
by $\delta_t/\tau$.

\noindent\textit{\textbf{Upper bound on Term 2:}}
Since Term 2 involves the maximum cosine similarity,
we take the maximum over all $K$ prototypes
in~\eqref{eq:cosine_similarity_interval}, giving

\begin{equation}
\max_k s_{j,k}^{(t)}-\delta_t
\leq
\max_k s_{j,k}^{(t+1)}
\leq
\max_k s_{j,k}^{(t)}+\delta_t.
\end{equation}

\noindent Subtracting $\max_k s_{j,k}^{(t)}$ from all
sides, dividing by $\tau>0$, and expressing the resulting
inequality in absolute value form yields

\begin{equation}
\left|
\frac{\max_k s_{j,k}^{(t+1)}}{\tau}
-
\frac{\max_k s_{j,k}^{(t)}}{\tau}
\right|
\leq
\frac{\delta_t}{\tau}.
\label{eq:maximum_similarity_bound}
\end{equation}

\noindent Thus, Term 2 is also bounded by $\delta_t/\tau$.

\noindent\textit{\textbf{Combining the bounds on Term 1 and Term 2:}}
Substituting the upper bounds obtained
in~\eqref{eq:log_sum_exp_bound}
and~\eqref{eq:maximum_similarity_bound}
into~\eqref{eq:contrastive_loss_difference} yields

\begin{equation}
\begin{aligned}
\left|
\mathcal{L}_C^{(t+1)}(\mathbf{X}_j)
-
\mathcal{L}_C^{(t)}(\mathbf{X}_j)
\right|
&\leq
\frac{\delta_t}{\tau}+\frac{\delta_t}{\tau}\\
&\leq
\frac{2\delta_t}{\tau}.
\end{aligned}
\label{eq:contrastive_loss_variation}
\end{equation}

\noindent Thus, the change in the contrastive regularization
loss introduced by global prototype aggregation is bounded
by $2\delta_t/\tau$.

\noindent\textbf{4) One-Round Objective Deviation Bound:}
Having established the upper bound on the change in the
contrastive regularization loss, we now return to the
change in the local objective introduced by global
prototype aggregation in~\eqref{eq:server_objective_change}.
Using the upper bound in~\eqref{eq:contrastive_loss_variation},
the property $a\leq|a|$, and $\lambda\geq0$, we obtain

\begin{equation}
\begin{aligned}
&F_i(\boldsymbol{\theta}_i^{(t+1)},\mathbf{P}^{(g,t+1)}) -F_i(\boldsymbol{\theta}_i^{(t+1)},\mathbf{P}^{(g,t)})\\
&=
\frac{\lambda}{m_i}
\sum_{j=1}^{m_i}
\left[
\mathcal{L}_C^{(t+1)}(\mathbf{X}_j)
-
\mathcal{L}_C^{(t)}(\mathbf{X}_j)
\right]\\
&\leq
\frac{\lambda}{m_i}
\sum_{j=1}^{m_i}\frac{2\delta_t}{\tau}
=
\frac{2\lambda}{\tau}\delta_t.
\end{aligned}
\label{eq:server_objective_variation}
\end{equation}

\noindent Rearranging to express the local objective
after global prototype aggregation gives

\begin{equation}
\begin{aligned}
&F_i(\boldsymbol{\theta}_i^{(t+1)},\mathbf{P}^{(g,t+1)})
\leq
F_i(\boldsymbol{\theta}_i^{(t+1)},\mathbf{P}^{(g,t)})
+
\frac{2\lambda}{\tau}\delta_t.
\end{aligned}
\end{equation}

\noindent Finally, substituting the local objective
after local training
from~\eqref{eq:client_objective_variation} yields

\begin{equation}
\begin{aligned}
&F_i(\boldsymbol{\theta}_i^{(t+1)},\mathbf{P}^{(g,t+1)})
\leq
F_i(\boldsymbol{\theta}_i^{(t)},\mathbf{P}^{(g,t)})
-\Delta_i^{(t)}
+\frac{2\lambda}{\tau}\delta_t.
\end{aligned}
\end{equation}

\noindent Using the notation defined
in~\eqref{eq:round_objective}, the upper bound on the
local objective after one communication round is
therefore given by

\begin{equation}
F_i^{(t+1)}
\leq
F_i^{(t)}-\Delta_i^{(t)}
+\frac{2\lambda}{\tau}\delta_t,
\end{equation}

\noindent which completes the proof for Theorem~2.

\begin{strip}

\section{Optimized Hyperparameters}
\label{appendix:hyperparameters}

{
Tables~\ref{tab:optimized_hyperparameters_d1}--%
\ref{tab:optimized_hyperparameters_d3} present the final 
hyperparameter configurations selected through optimization 
for each federated learning method and backbone architecture 
on Dataset~1, Dataset~2, and Dataset~3, respectively. 
The reported configurations include the learning rate, optimizer, 
architecture-specific hyperparameters, and method-specific 
hyperparameters, where applicable.
}
\par\medskip
\begin{center}
\captionof{table}{{Optimized hyperparameter configurations for Dataset~1}}
\footnotesize
\setlength{\tabcolsep}{3pt}
\renewcommand{\arraystretch}{1.2}

\begin{tabular}{llcccccccc}
\toprule
\textbf{Method} &
\textbf{Backbone} &
{\textbf{\shortstack{Learning\\rate}}} &
\textbf{Optimizer} &
{\textbf{\shortstack{Hidden\\dimension}}} &
{\textbf{\shortstack{No. of\\layers}}} &
{\textbf{\shortstack{Dropout\\rate}}} &
{\textbf{\shortstack{Kernel\\size}}} &
{\textbf{\shortstack{Attention\\heads}}} &
\textbf{\shortstack{Method-specific\\hyperparameters}} \\
\midrule

\multirow{3}{*}{FedAvg}
& LSTM
& $2\times10^{-4}$ & AdamW & 256 & 2 & 0.2 & N/A & N/A & N/A \\

& TCN
& $5\times10^{-3}$ & Adam & 128 & 4 & 0.3 & 5 & N/A & N/A \\

& Transformer
& $1\times10^{-4}$ & AdamW & 256 & 2 & 0.1 & N/A & 4 & N/A \\

\midrule

\multirow{3}{*}{FedProx}
& LSTM
& $2\times10^{-4}$ & Adam & 256 & 2 & 0.2 & N/A & N/A & $\mu=$ 0.01 \\

& TCN
& $3.5\times10^{-4}$ & Adam & 128 & 4 & 0.2 & 5 & N/A & $\mu=$ 0.02 \\

& Transformer
& $1\times10^{-4}$ & AdamW & 256 & 2 & 0.1 & N/A & 4 & $\mu=$ 0.01 \\

\midrule

\multirow{3}{*}{FedBN}
& LSTM
& $2\times10^{-3}$ & Adam & 128 & 2 & 0.2 & N/A & N/A & N/A \\

& TCN
& $1\times10^{-3}$ & Adam & 128 & 4 & 0.2 & 5 & N/A & N/A \\

& Transformer
& $2.5\times10^{-4}$ & AdamW & 256 & 2 & 0.2 & N/A & 4 & N/A \\

\midrule

\multirow{3}{*}{MOON}
& LSTM
& $1\times10^{-4}$ & AdamW & 128 & 2 & 0.3 & N/A & N/A & N/A \\

& TCN
& $2.5\times10^{-4}$ & AdamW & 128 & 4 & 0.2 & 5 & N/A & N/A \\

& Transformer
& $3.5\times10^{-4}$ & AdamW & 256 & 3 & 0.4 & N/A & 8 & N/A \\

\midrule

\multirow{3}{*}{SCAFFOLD}
& LSTM
& $1\times10^{-4}$ & AdamW & 128 & 2 & 0.2 & N/A & N/A & N/A \\

& TCN
& $3.5\times10^{-4}$ & Adam & 128 & 4 & 0.3 & 3 & N/A & N/A \\

& Transformer
& $3.5\times10^{-4}$ & AdamW & 256 & 3 & 0.5 & N/A & 4 & N/A \\

\midrule

\multirow{3}{*}{DFA}
& LSTM
& $1\times10^{-4}$ & Adam & 256 & 2 & 0.2 & N/A & N/A & N/A \\

& TCN
& $5\times10^{-3}$ & AdamW & 128 & 4 & 0.3 & 5 & N/A & N/A \\

& Transformer
& $2\times10^{-4}$ & Adam & 256 & 2 & 0.1 & N/A & 4 & N/A \\
\midrule

\multirow{3}{*}{uFedProto}
& LSTM
& $3\times10^{-3}$ & AdamW & 256 & 1 & 0.2 & N/A & N/A &
$K=12,\ \lambda=0.1,\ \tau=0.1$ \\

& TCN
& $2\times10^{-3}$ & AdamW & 128 & 4 & 0.3 & 5 & N/A &
$K=12,\ \lambda=0.1,\ \tau=0.07$ \\

& Transformer
& $5\times10^{-5}$ & AdamW & 256 & 2 & 0.1 & N/A & 4 &
$K=12,\ \lambda=0.1,\ \tau=0.05$ \\

\bottomrule
\end{tabular}

\par\vspace{2mm}
\begin{minipage}{0.98\linewidth}
\footnotesize
\raggedright
{

\textit{Note:} Hidden dimension and number of layers refer to 
the corresponding backbone architecture. Kernel size and attention 
heads are specific to TCN and Transformer, respectively. The FedProx proximal regularization coefficient is denotes by
$\mu$, while 
$K$, $\lambda$, and $\tau$ denote the number of global prototypes, 
contrastive regularization coefficient, and temperature parameter 
in uFedProto, respectively. N/A indicates an inapplicable hyperparameter.

}
\end{minipage}

\label{tab:optimized_hyperparameters_d1}
\end{center}
\end{strip}

\mbox{}
\par
\newpage
\onecolumn

\begin{table}[!htbp]
\caption{{Optimized hyperparameter configurations for Dataset~2}}
\centering
\footnotesize
\setlength{\tabcolsep}{3pt}
\renewcommand{\arraystretch}{1.2}

\begin{tabular}{llcccccccc}
\toprule
\textbf{Method} &
\textbf{Backbone} &
{\textbf{\shortstack{Learning\\rate}}} &
\textbf{Optimizer} &
{\textbf{\shortstack{Hidden\\dimension}}} &
{\textbf{\shortstack{No. of\\layers}}} &
{\textbf{\shortstack{Dropout\\rate}}} &
{\textbf{\shortstack{Kernel\\size}}} &
{\textbf{\shortstack{Attention\\heads}}} &
\textbf{\shortstack{Method-specific\\hyperparameters}} \\
\midrule

\multirow{3}{*}{FedAvg}
& LSTM
& $3\times10^{-4}$ & Adam & 256 & 4 & 0.2 & N/A & N/A & N/A \\

& TCN
& $2\times10^{-3}$ & AdamW & 128 & 4 & 0.3 & 5 & N/A & N/A \\

& Transformer
& $5\times10^{-5}$ & Adam & 256 & 2 & 0.1 & N/A & 4 & N/A \\

\midrule

\multirow{3}{*}{FedProx}
& LSTM
& $1\times10^{-4}$ & Adam & 256 & 4 & 0.2 & N/A & N/A & $\mu=$ 0.03 \\

& TCN
& $5\times10^{-3}$ & AdamW & 128 & 4 & 0.3 & 5 & N/A & $\mu=$ 0.03 \\

& Transformer
& $3\times10^{-4}$ & Adam & 256 & 2 & 0.1 & N/A & 4 & $\mu=$ 0.03 \\

\midrule

\multirow{3}{*}{FedBN}
& LSTM
& $1\times10^{-4}$ & AdamW & 256 & 4 & 0.2 & N/A & N/A & N/A \\

& TCN
& $3.2\times10^{-3}$ & AdamW & 128 & 4 & 0.3 & 5 & N/A & N/A \\

& Transformer
& $5\times10^{-4}$ & Adam & 256 & 2 & 0.1 & N/A & 4 & N/A \\

\midrule

\multirow{3}{*}{MOON}
& LSTM
& $2\times10^{-4}$ & Adam & 256 & 4 & 0.1 & N/A & N/A & N/A \\

& TCN
& $3\times10^{-3}$ & Adam & 128 & 4 & 0.2 & 5 & N/A & N/A \\

& Transformer
& $1\times10^{-4}$ & AdamW & 256 & 2 & 0.1 & N/A & 4 & N/A \\

\midrule

\multirow{3}{*}{SCAFFOLD}
& LSTM
& $3\times10^{-4}$ & Adam & 256 & 4 & 0.2 & N/A & N/A & N/A \\

& TCN
& $1\times10^{-3}$ & Adam & 128 & 4 & 0.2 & 5 & N/A & N/A \\

& Transformer
& $1\times10^{-4}$ & AdamW & 256 & 2 & 0.2 & N/A & 4 & N/A \\

\midrule

\multirow{3}{*}{DFA}
& LSTM
& $1\times10^{-4}$ & Adam & 256 & 2 & 0.2 & N/A & N/A & N/A \\

& TCN
& $4\times10^{-3}$ & Adam & 128 & 4 & 0.2 & 5 & N/A & N/A \\

& Transformer
& $2\times10^{-4}$ & AdamW & 256 & 2 & 0.2 & N/A & 4 & N/A \\

\midrule

\multirow{3}{*}{uFedProto}
& LSTM
& $1\times10^{-3}$ & Adam & 256 & 1 & 0.2 & N/A & N/A &
$K=36,\ \lambda=0.2,\ \tau=0.1$ \\

& TCN
& $1\times10^{-3}$ & AdamW & 128 & 4 & 0.3 & 5 & N/A &
$K=36,\ \lambda=0.2,\ \tau=0.1$ \\

& Transformer
& $4\times10^{-4}$ & Adam & 256 & 4 & 0.1 & N/A & 8 &
$K=36,\ \lambda=0.2,\ \tau=0.05$ \\

\bottomrule
\end{tabular}

\par\vspace{2mm}
\begin{minipage}{0.98\linewidth}
\footnotesize
\raggedright
{

\textit{Note:} Hidden dimension and number of layers refer to 
the corresponding backbone architecture. Kernel size and attention 
heads are specific to TCN and Transformer, respectively. The FedProx proximal regularization coefficient is denotes by
$\mu$, while 
$K$, $\lambda$, and $\tau$ denote the number of global prototypes, 
contrastive regularization coefficient, and temperature parameter 
in uFedProto, respectively. N/A indicates an inapplicable hyperparameter.

}
\end{minipage}

\label{tab:optimized_hyperparameters_d2}
\end{table}

\begin{table}[!htbp]
\caption{{Optimized hyperparameter configurations for Dataset~3}}
\centering
\footnotesize
\setlength{\tabcolsep}{3pt}
\renewcommand{\arraystretch}{1.2}

\begin{tabular}{llcccccccc}
\toprule
\textbf{Method} &
\textbf{Backbone} &
{\textbf{\shortstack{Learning\\rate}}} &
\textbf{Optimizer} &
{\textbf{\shortstack{Hidden\\dimension}}} &
{\textbf{\shortstack{No. of\\layers}}} &
{\textbf{\shortstack{Dropout\\rate}}} &
{\textbf{\shortstack{Kernel\\size}}} &
{\textbf{\shortstack{Attention\\heads}}} &
\textbf{\shortstack{Method-specific\\hyperparameters}} \\
\midrule

\multirow{3}{*}{FedAvg}
& LSTM
& $3\times10^{-4}$ & AdamW & 256 & 2 & 0.3 & N/A & N/A & N/A \\

& TCN
& $1\times10^{-3}$ & AdamW & 128 & 4 & 0.3 & 5 & N/A & N/A \\

& Transformer
& $1\times10^{-4}$ & AdamW & 256 & 2 & 0.1 & N/A & 4 & N/A \\

\midrule

\multirow{3}{*}{FedProx}
& LSTM
& $2\times10^{-4}$ & Adam & 256 & 2 & 0.2 & N/A & N/A &
$\mu=0.05$ \\

& TCN
& $5\times10^{-4}$ & AdamW & 128 & 4 & 0.4 & 5 & N/A &
$\mu=0.05$ \\

& Transformer
& $5\times10^{-5}$ & AdamW & 256 & 4 & 0.2 & N/A & 4 &
$\mu=0.05$ \\

\midrule

\multirow{3}{*}{FedBN}
& LSTM
& $5\times10^{-4}$ & AdamW & 256 & 2 & 0.3 & N/A & N/A & N/A \\

& TCN
& $1\times10^{-3}$ & AdamW & 128 & 4 & 0.2 & 5 & N/A & N/A \\

& Transformer
& $2\times10^{-4}$ & Adam & 256 & 2 & 0.1 & N/A & 4 & N/A \\

\midrule

\multirow{3}{*}{MOON}
& LSTM
& $2\times10^{-4}$ & Adam & 256 & 2 & 0.3 & N/A & N/A & N/A \\

& TCN
& $5\times10^{-4}$ & Adam & 128 & 4 & 0.3 & 5 & N/A & N/A \\

& Transformer
& $1\times10^{-4}$ & AdamW & 256 & 2 & 0.2 & N/A & 4 & N/A \\

\midrule

\multirow{3}{*}{SCAFFOLD}
& LSTM
& $1\times10^{-4}$ & AdamW & 256 & 2 & 0.2 & N/A & N/A & N/A \\

& TCN
& $8\times10^{-4}$ & Adam & 128 & 4 & 0.3 & 5 & N/A & N/A \\

& Transformer
& $5\times10^{-5}$ & AdamW & 256 & 4 & 0.3 & N/A & 4 & N/A \\

\midrule

\multirow{3}{*}{DFA}
& LSTM
& $3\times10^{-4}$ & Adam & 256 & 2 & 0.2 & N/A & N/A & N/A \\

& TCN
& $7\times10^{-4}$ & AdamW & 128 & 4 & 0.4 & 5 & N/A & N/A \\

& Transformer
& $2\times10^{-4}$ & Adam & 256 & 2 & 0.2 & N/A & 4 & N/A \\

\midrule

\multirow{3}{*}{uFedProto}
& LSTM
& $5\times10^{-4}$ & AdamW & 256 & 2 & 0.2 & N/A & N/A &
$K=12,\ \lambda=0.1,\ \tau=0.1$ \\

& TCN
& $1\times10^{-3}$ & AdamW & 128 & 4 & 0.3 & 5 & N/A &
$K=12,\ \lambda=0.1,\ \tau=0.1$ \\

& Transformer
& $1\times10^{-4}$ & AdamW & 256 & 2 & 0.1 & N/A & 4 &
$K=12,\ \lambda=0.2,\ \tau=0.05$ \\

\bottomrule
\end{tabular}

\par\vspace{2mm}
\begin{minipage}{0.98\linewidth}
\footnotesize
\raggedright
{

\textit{Note:} Hidden dimension and number of layers refer to 
the corresponding backbone architecture. Kernel size and attention 
heads are specific to TCN and Transformer, respectively. The FedProx proximal regularization coefficient is denotes by
$\mu$, while 
$K$, $\lambda$, and $\tau$ denote the number of global prototypes, 
contrastive regularization coefficient, and temperature parameter 
in uFedProto, respectively. N/A indicates an inapplicable hyperparameter.

}
\end{minipage}

\label{tab:optimized_hyperparameters_d3}
\end{table}

\end{document}